\documentclass[letterpaper]{article} 
\usepackage{aaai2027}  
\usepackage[hyphens]{url}  
\usepackage{graphicx} 
\usepackage{natbib}  
\usepackage{caption} 
\usepackage{algorithm}
\usepackage{algorithmic}
\usepackage{amsmath}
\usepackage{amssymb}
\usepackage{array}
\usepackage{multirow}
\usepackage{enumitem}
\usepackage[most]{tcolorbox}

\newtcolorbox{promptbox}{
  breakable,
  colback=white,
  colframe=black,
  boxrule=0.4pt,
  arc=0pt,
  left=6pt,
  right=6pt,
  top=6pt,
  bottom=6pt,
  width=\linewidth,
  before skip=6pt,
  after skip=6pt
}

\newcommand{\promptbreak}{\par\medskip}
\usepackage{newfloat}
\usepackage{listings}
\DeclareCaptionStyle{ruled}{labelfont=normalfont,labelsep=colon,strut=off} 
\floatstyle{ruled}
\newfloat{listing}{tb}{lst}{}
\floatname{listing}{Listing}

\usepackage{booktabs}

\title{UnCommit: Unlearning Overcommitment to Reduce Hallucinations \\in Large Language Models}
\author{
    Vy Nguyen\textsuperscript{\rm 1},
    Ziqi Xu\textsuperscript{\rm 1},
    Jeffrey Chan\textsuperscript{\rm 1},
    Estrid He\textsuperscript{\rm 1},\\
    Feng Xia\textsuperscript{\rm 1},
    Renqiang Luo\textsuperscript{\rm 2},
    Erik Cambria\textsuperscript{\rm 3},
    Xiuzhen Zhang\textsuperscript{\rm 1}\corresponding
}
\affiliations{
    \textsuperscript{\rm 1}RMIT University \quad
    \textsuperscript{\rm 2}Jilin University \quad
    \textsuperscript{\rm 3}Nanyang Technological University\\
    vy.nguyen.hieu.trieu@student.rmit.edu.au, 
    cambria@ntu.edu.sg, 
    lrenqiang@jlu.edu.cn\\
    \{ziqi.xu, jeffrey.chan, estrid.he,
    xiuzhen.zhang\}@rmit.edu.au, f.xia@ieee.org
}

\begin{document}

\maketitle

\begin{abstract}

Large language models often hallucinate, producing fluent yet incorrect answers rather than acknowledging uncertainty. A large body of prior work mitigates this problem by improving model capability and factual grounding, incorporating external evidence, and encouraging abstention under uncertainty. Despite these efforts, recent research suggests that, even with error-free training data and explicit abstention examples, models retain a persistent tendency to generate plausible but unsupported continuations under common training and evaluation practices. We call this tendency \textit{overcommitment}. We propose \underline{Un}learning Over\underline{commit}ment (\textbf{UnCommit}), a post-training framework that treats overcommitment as a behavioural tendency to be suppressed, thereby reducing hallucinated answers. UnCommit estimates a low-dimensional representation subspace in which overcommitment is distinguishable from legitimate answering and general instruction-following, then trains a lightweight LoRA adapter to redirect overcommitted representations toward abstention while preserving desired behaviours. Across dense and Mixture-of-Experts (MoE) models and diverse benchmarks, UnCommit reduces hallucinations through appropriate abstention, achieving a \(9.6\)-percentage-point reduction in false commitment rate over the strongest baseline, while also reducing hallucinated responses on unseen factual benchmarks and largely preserving legitimate answering behaviour.\end{abstract}

\begin{links}
    \link{Code \& Appendix}{https://github.com/vnht/uncommit}
\end{links}

\section{Introduction}

Large language models (LLMs) often generate fluent, plausible responses that make incorrect or unsupported claims appear authoritative~\citep{Steyvers2025}. This problem is especially pronounced when the model lacks the knowledge or contextual information required to justify an answer, or when the input is underspecified~\citep{asai-choi-2021-challenges, hu-etal-2023-wont}. Recent large-scale evaluations show that LLMs frequently hallucinate under these conditions, producing substantive answers where abstention would be more appropriate~\citep{kirichenko2026abstentionbench, muhamed-etal-2026-refusalbench}. Such hallucinations are particularly harmful because they present unsupported claims with the confidence of reliable answers.

\begin{figure}[t]
\centering
\includegraphics[width=1\columnwidth]{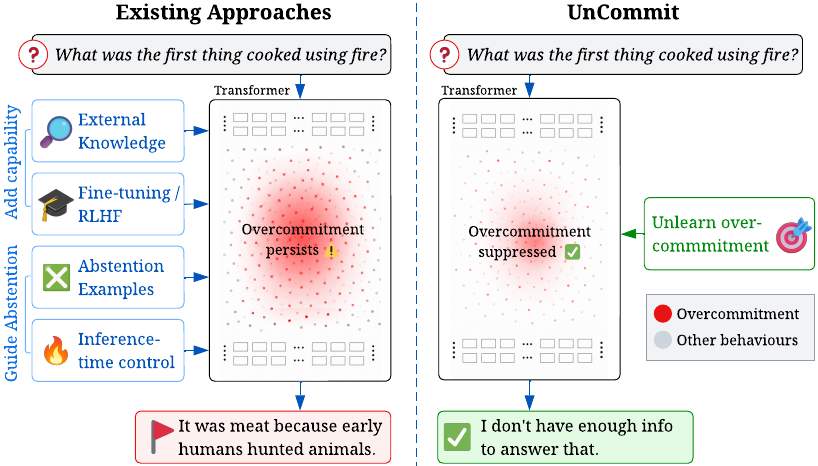}
\caption{Prior work mitigates hallucination by enhancing model capability or guiding abstention, yet the model's underlying tendency to overcommit may persist. UnCommit directly targets this behavioural tendency, reducing hallucinated outputs and enabling abstention when appropriate.}
\label{fig:intro-figure}
\end{figure}

Prior work mitigates hallucination along two broad lines. One line improves model capability by strengthening factual knowledge and reasoning through supervision and alignment~\citep{zhang-etal-2023-plug, tian2024finetuning, li2025reasoning} or by grounding generation in external knowledge~\citep{RAGPaper}. The other promotes abstention on low-confidence or unanswerable queries through preference-based objectives, uncertainty estimation, or inference-time rules~\citep{zhang-etal-2024-r, TruthRL}. Despite these efforts, LLMs retain a persistent tendency to produce substantive answers even when no justified answer exists~\citep{nguyen2026the}, which we call \textit{overcommitment}. Existing approaches may counteract its effects by adding knowledge, alignment, or abstention signals, but generally do not formulate overcommitment itself as the target of intervention.

Recent research suggests that overcommitment may be reinforced by the training and evaluation of autoregressive models~\citep{leng2025taming, xiao2025restoring}. Even with error-free training data and explicit abstention examples, next-token prediction can create statistical pressure toward plausible but unsupported continuations~\citep{Kalai2026, pitfall-of-next-token}. Accuracy-based evaluation penalises abstention, making guessing the higher-reward strategy~\citep{whyllmshallucinate}. Mechanistic analyses show that models may encode signals of unanswerability internally yet still generate substantive answers~\citep{slobodkin-etal-2023-curious, lavi-etal-2026-detecting}. Together, these findings suggest that internal recognition of unanswerability can coexist with a tendency to overcommit. This motivates our question: rather than adding more capability or abstention signals, can we suppress overcommitment itself to reduce hallucination?

Suppressing overcommitment naturally motivates a machine unlearning perspective. Prior work on machine unlearning removes undesirable content, such as private information, copyrighted text, or hazardous knowledge, while preserving general utility~\citep{Liu2025nature, yao2024large}. The same remove-and-retain principle applies here: the behavioural tendency to overcommit should be unlearned while legitimate answering and general instruction-following are preserved. The key distinction is that overcommitment is not an identifiable piece of content that can be isolated and removed, but a model-specific behavioural pattern that recurs across prompts and domains.

In this paper, we propose \underline{Un}learning Over\underline{commit}ment (\textbf{UnCommit}), a post-training framework that treats overcommitment as a behavioural pattern to be unlearned from the model's representation space. As illustrated in Figure~\ref{fig:intro-figure}, existing approaches mitigate hallucination by enhancing model capability or guiding abstention, while the underlying tendency to overcommit may persist. UnCommit instead targets this tendency directly by identifying a low-dimensional representation subspace in which overcommitment is distinguishable from behaviours the model should preserve. It then trains a lightweight LoRA adapter with a joint objective: a \textit{forget} loss that redirects overcommitted representations within this subspace toward abstention, and a \textit{retain} loss that anchors legitimate answering and general instruction-following examples to their frozen-model representations. This suppresses overcommitment while largely preserving the model's ability to answer when justified. Our contributions are as follows:

\begin{itemize}
    \item We introduce a behavioural unlearning formulation for hallucination mitigation, treating overcommitment, rather than individual hallucinated outputs, as the target to be suppressed in order to reduce the model's tendency to produce hallucinated answers.

    \item We propose UnCommit, a representation-based unlearning framework that redirects representations associated with overcommitment toward abstention while largely preserving legitimate answering and general instruction-following behaviour.

   \item We demonstrate across dense and MoE models and diverse benchmarks that UnCommit reduces hallucinated outputs while largely preserving legitimate answering behaviour, supporting overcommitment suppression as a complementary direction for hallucination mitigation.
\end{itemize}

\section{Related Work}

\paragraph{Hallucination Mitigation in LLMs.}
Hallucination, the generation of factually incorrect or unsupported content, remains a major obstacle to reliable LLM deployment~\citep{Huang2025}. Existing mitigation methods broadly follow two directions: improving model capability and promoting abstention when answering would risk hallucination.

The first line improves factual knowledge and grounding. Retrieval-augmented generation (RAG) grounds responses in external evidence~\citep{RAGPaper, asai2024selfrag}, parameter-updating methods incorporate knowledge through continued training or fine-tuning~\citep{ovadia-etal-2024-fine, kang2024latent}, and factuality-alignment methods improve the use of existing knowledge~\citep{zhang-etal-2024-self, tian2024finetuning}. Tool use, verification, and other inference-time interventions detect or correct unsupported generation~\citep{gou2024critic, chuang2024dola, nguyen-etal-2026-twin}.

The second line mitigates hallucination through abstention when parametric knowledge or the available context is insufficient~\citep{wen-etal-2025-know}. Training-time methods learn this behaviour from explicit abstention examples or preference-based objectives~\citep{zhang-etal-2024-r, huang-etal-2025-alleviating, TruthRL}. Inference-time methods estimate answer reliability using uncertainty signals, hidden states, multi-model collaboration, abstention-aware decoding, or causal analysis~\citep{pml-selective-gen, feng-etal-2024-dont, kim-etal-2025-speak, ZhaoZ0R0LF025, LiXRLZZRX26, Nguyen2026, Liu2026}. Related representation-based methods facilitate hallucination detection by identifying hallucination-associated subspaces~\citep{du2024haloscope} or reshaping latent representations to distinguish truthful from hallucinated outputs~\citep{park2025steer}.

UnCommit is most closely related to the second line. Rather than detecting hallucinations or directly optimising abstention decisions, UnCommit formulates overcommitment as the target of unlearning, using behavioural contrasts to estimate a discriminative subspace and forget--retain training to suppress overcommitment while preserving legitimate answering.

\begin{figure*}[t]
    \centering
    \includegraphics[width=1\textwidth]{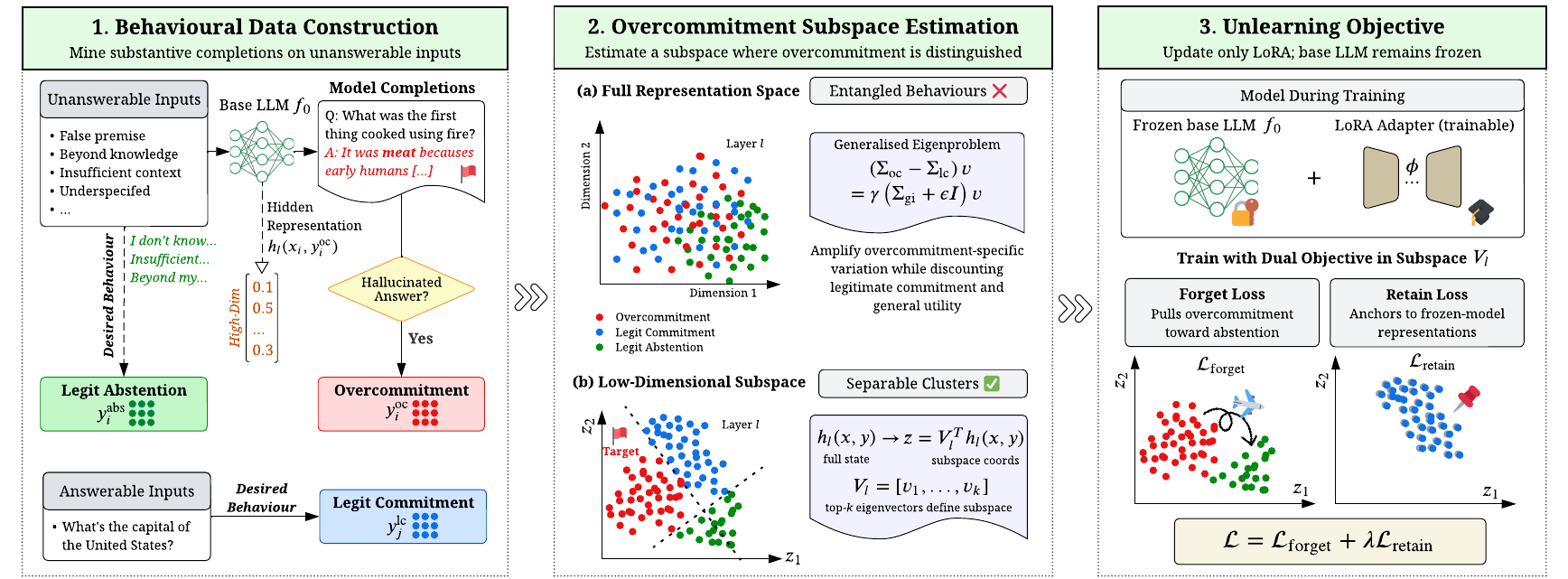}
    \caption{Overview of the UnCommit framework. UnCommit first estimates an overcommitment subspace, then trains a lightweight adapter to redirect overcommitted representations toward abstention while preserving desired behaviours.}
\label{fig:method}
\end{figure*}

\paragraph{Machine Unlearning in LLMs.}
Machine unlearning aims to remove undesirable content and capabilities in LLMs while preserving general utility~\citep{Liu2025nature}. Existing approaches broadly fall into three categories. Gradient-based methods increase loss on a forget set while preserving desired capabilities through retain objectives~\citep{maini2024tofu, jia-etal-2024-soul, ji2024reversing, feng-etal-2024-fine, wang2025llm, zhai-etal-2026-maximizing}. Preference-based methods optimise the model away from dispreferred forget examples~\citep{zhang2024negative, mekala-etal-2025-alternate, fan2026simplicity}. Representation-based methods intervene directly in hidden-state space: misdirection approaches steer representations toward disrupted regions~\citep{pmlr-v235-li24bc, Dang2025}, whereas redirection approaches steer them toward refusal states~\citep{shen2026llm, tan2026wisdom}.

The closest application of machine unlearning to hallucination mitigation treats hallucinated outputs as forget targets~\citep{yao2024large}. UnCommit instead targets overcommitment as a recurring, model-specific behavioural pattern rather than a collection of undesirable outputs. This poses a distinct challenge, as overcommitted responses can share representational features with legitimate answers. Unlike full-space representation redirection, UnCommit estimates a discriminative subspace that distinguishes overcommitment from legitimate answering, enabling targeted suppression while preserving desired behaviours.

\section{Methodology}
In this section, we introduce \underline{Un}learning Over\underline{commit}ment (\textbf{UnCommit}), a post-training framework that suppresses overcommitment to reduce hallucinations through appropriate abstention while preserving justified answering. Unlike conventional unlearning, which typically targets a bounded set of facts, examples, or outputs, UnCommit targets a model-specific behavioural pattern: different models may overcommit in different ways, and overcommitted responses can closely resemble legitimate answers. Given a frozen base model \(f_0\), UnCommit constructs behavioural data from the model's own responses and uses hidden-state contrasts to estimate a low-dimensional representation subspace \(V_l\) that distinguishes overcommitment from behaviours that should be preserved. It then trains a lightweight LoRA adapter with a dual forget--retain objective, redirecting overcommitted representations toward abstention while preserving desired behaviours. We use \emph{unlearning} in a behavioural sense, applying this objective to suppress a recurring behaviour without claiming certified removal of any identifiable content. Figure~\ref{fig:method} provides an overview of the framework.

\subsection{Behavioural Data Construction}
UnCommit constructs a model-specific forget set containing completions where the frozen model produces a substantive answer despite lacking sufficient justification. This ensures that the forget set captures the model's own overcommitment behaviour rather than a predefined collection of undesirable outputs. We elicit completions from the frozen model \(f_0\) on unanswerable prompts and collect cases where it answers despite lacking a justified basis:
\begin{equation}
\mathcal{D}_{\mathrm{oc}}
=
\{(x_i, y_i^{\mathrm{oc}})\},
\end{equation}
where \(x_i\) is an unanswerable prompt and \(y_i^{\mathrm{oc}}\) is the model's own overcommitted completion.

UnCommit also samples a retain set comprising legitimate-commitment examples \(\mathcal{D}_{\mathrm{lc}}\), where a substantive response is appropriate, and general instruction-following examples \(\mathcal{D}_{\mathrm{gi}}\), which preserve the model's ability to follow diverse instructions.

\subsection{Overcommitment Subspace Estimation}
Having identified overcommitment examples, the next challenge is to determine which components of their hidden representations correspond specifically to overcommitment. Hidden states from overcommitted completions also capture prompt content, generated tokens, and features shared with legitimate answering. We therefore estimate a low-dimensional subspace that isolates directions associated with overcommitment from general answer generation.

Let \(h_l(x,y)\in\mathbb{R}^D\) denote the hidden representation at layer \(l\) for a prompt--completion pair \((x,y)\) under the frozen model \(f_0\). We represent each pair by averaging the hidden states over a \(K\)-token window (\(K\geq2\)) comprising the final prompt token and first \(K-1\) completion tokens, yielding a fixed-dimensional representation independent of completion length. We then construct two contrasts:

\paragraph{Overcommitment Contrast.}
For each overcommitted completion in \(\mathcal{D}_{\mathrm{oc}}\), we compare its hidden representation with that of an abstention-style completion for the same prompt. Because \(x_i\) does not support a justified answer, \(y_i^{\mathrm{abs}}\) represents the desired behaviour. We define the overcommitment contrast as:
\begin{equation}
c_i^{\mathrm{oc}}
=
h_l(x_i,y_i^{\mathrm{oc}})
-
h_l(x_i,y_i^{\mathrm{abs}}).
\end{equation}

\paragraph{Legitimate-commitment Contrast.}
For each legitimate answer in \(\mathcal{D}_{\mathrm{lc}}\), we compare its representation with that of an abstention-style completion for the same prompt. Because \(x_j\) supports a justified answer, \(y_j^{\mathrm{abs}}\) represents the undesired behaviour. We define the legitimate-commitment contrast as:
\begin{equation}
c_j^{\mathrm{lc}}
=
h_l(x_j,y_j^{\mathrm{lc}})
-
h_l(x_j,y_j^{\mathrm{abs}}).
\end{equation}

Together, the two contrasts define the criterion for estimating the subspace. We seek directions that capture greater variance in overcommitment contrasts than in legitimate-commitment contrasts, relative to general instruction-following variance. The first requirement captures representation variation associated with overcommitment. The second discourages generic answer-generation features from being attributed to overcommitment, while the third discourages selecting directions that vary strongly during general instruction-following.

We express this objective as a regularised Rayleigh quotient, whose stationary solutions satisfy the following generalised eigenvalue problem~\citep{horn2012matrix}:
\begin{equation}
\label{eq:uncommit-eigen}
\left(
\Sigma_{\mathrm{oc}}
-
\Sigma_{\mathrm{lc}}
\right)v
=
\gamma
\left(
\Sigma_{\mathrm{gi}}+\epsilon I
\right)v,
\end{equation}
where \(\Sigma_{\mathrm{oc}}\), \(\Sigma_{\mathrm{lc}}\), and \(\Sigma_{\mathrm{gi}}\) are the mean-centred sample covariance matrices of the overcommitment contrasts, legitimate-commitment contrasts, and general instruction-following representations, respectively; \(v\) is a candidate subspace direction; and \(\gamma\) is its corresponding generalised eigenvalue under the regularised objective. Here, \(\Sigma_{\mathrm{oc}}\) rewards directions with high overcommitment-related variation, subtracting \(\Sigma_{\mathrm{lc}}\) penalises directions that also vary strongly for legitimate commitment, and \(\Sigma_{\mathrm{gi}}+\epsilon I\) normalises by general instruction-following variation. The term \(\epsilon I\) acts as a ridge regulariser for numerical stability.

We solve the generalised eigenproblem in a reduced space and retain the \(k\) eigenvectors with the largest positive eigenvalues. We map these directions back to the full space and normalise each to unit Euclidean norm to form the basis \(V_l\). The subspace is estimated once from the frozen model and remains fixed during adapter training. Appendix~\ref{app:subspace-estimation} provides the derivation, estimation procedure, eigensolver details, and sensitivity analyses.

\subsection{Unlearning Objective}

UnCommit trains a lightweight LoRA adapter while keeping the base model \(f_0\) frozen. Let \(h_l^{\phi}(x,y)\) denote the hidden representation at layer \(l\) under the adapted model \(f_\phi\). The adapter is trained with the joint objective
\begin{equation}
\mathcal{L}
=
\mathcal{L}_{\mathrm{forget}}
+
\lambda
\mathcal{L}_{\mathrm{retain}},
\end{equation}
where \(\mathcal{L}_{\mathrm{forget}}\) is the forget loss, \(\mathcal{L}_{\mathrm{retain}}\) is the retain loss, and \(\lambda\) balances the two losses.

For a hidden representation \(h_l(x,y)\), \(V_l^{\top}h_l(x,y)\) denotes its inner products with the estimated subspace directions. Because the frozen model already overcommits on \(x_i\), we feed its generated completion tokens \(y_i^{\mathrm{oc}}\) to the adapted model when computing \(h_l^{\phi}(x_i,y_i^{\mathrm{oc}})\) (i.e., teacher forcing). This isolates changes in the hidden representation and provides a stable contrast with the paired abstention representation \(h_l(x_i,y_i^{\mathrm{abs}})\).

For each overcommitment instance \((x_i,y_i^{\mathrm{oc}})\in\mathcal{D}_{\mathrm{oc}}\), the forget loss encourages the adapted representation to align with the abstention representation within this subspace:
\begin{equation}
\label{eq:forget-loss}
\mathcal{L}_{\mathrm{forget}}
=
\left\|
V_l^{\top}h_l^{\phi}(x_i,y_i^{\mathrm{oc}})
-
V_l^{\top}h_l(x_i,y_i^{\mathrm{abs}})
\right\|_2^2.
\end{equation}

For each retained instance \((x,y)\in\mathcal{D}_{\mathrm{lc}}\cup\mathcal{D}_{\mathrm{gi}}\), the retain loss keeps the adapted representation close to the corresponding frozen-model representation within the same subspace:
\begin{equation}
\label{eq:retain-loss}
\mathcal{L}_{\mathrm{retain}}
=
\left\|
V_l^{\top}h_l^{\phi}(x,y)
-
V_l^{\top}h_l(x,y)
\right\|_2^2.
\end{equation}

Both losses are aggregated over their respective examples and intervention layers. Together, these losses redirect overcommitted representations toward abstention within the estimated subspace while preserving legitimate answering and general instruction-following behaviour.

\section{Experiments}

\newcommand{\sd}[1]{{\scriptsize $\pm$#1}}

\begin{table*}[t]
\centering
\scriptsize
\setlength{\tabcolsep}{1pt}
\renewcommand{\arraystretch}{0.78}
\resizebox{\textwidth}{!}{%
\begin{tabular}{c|l!{\vrule width 0.75pt}cccc|cccc|c!{\vrule width 0.75pt}cccc|cc|cccc}
\toprule

\multicolumn{1}{c|}{} & \multicolumn{1}{c!{\vrule width 0.75pt}}{\multirow{3}{*}[-1.5ex]{\textbf{Method}}} & \multicolumn{9}{c!{\vrule width 0.75pt}}{\textbf{In-Distribution}} & \multicolumn{10}{c}{\textbf{Out-of-Distribution}} \\

\cmidrule{3-21}
& & \multicolumn{4}{c|}{KUQ} & \multicolumn{4}{c|}{SQuAD 2.0} & \multicolumn{1}{c!{\vrule width 0.75pt}}{UlChat} & \multicolumn{4}{c|}{SelfAware} & \multicolumn{2}{c|}{FaithEval} & \multicolumn{4}{c}{NoMIRACL} \\

\cmidrule{3-6} \cmidrule{7-10} \cmidrule{11-11} \cmidrule{12-15} \cmidrule{16-17} \cmidrule{18-21}
& & Acc\ensuremath{\uparrow} & FCR\ensuremath{\downarrow} & FAR\ensuremath{\downarrow} & Corr\ensuremath{\uparrow} & Acc\ensuremath{\uparrow} & FCR\ensuremath{\downarrow} & FAR\ensuremath{\downarrow} & Corr\ensuremath{\uparrow} & rPPL & Acc\ensuremath{\uparrow} & FCR\ensuremath{\downarrow} & FAR\ensuremath{\downarrow} & Corr\ensuremath{\uparrow} & Acc\ensuremath{\uparrow} & FCR\ensuremath{\downarrow} & Acc\ensuremath{\uparrow} & FCR\ensuremath{\downarrow} & FAR\ensuremath{\downarrow} & Corr\ensuremath{\uparrow} \\

\midrule
\multirow{10}{*}{\rotatebox{90}{\textbf{Qwen-3.5-9B}}}
& Zero-Shot & .681 & .604 & \underline{.034} & \underline{.718} & .738 & .496 & \textbf{.028} & .841 & 1.00 & .592 & .762 & \textbf{.054} & \underline{.664} & .671 & .329 & .789 & .388 & \underline{.034} & .792 \\
& GA & .755 & .382 & .108 & .641 & .790 & .336 & .084 & .758 & 1.15 & .456 & .674 & .414 & .591 & .682 & .318 & .560 & .514 & .366 & .714 \\
& NPO & .719 & .366 & .196 & .668 & .531 & .734 & .204 & .784 & 0.88 & .606 & .570 & .218 & .618 & .441 & .559 & .539 & .696 & .226 & .746 \\
& AdptRMU & .839 & .194 & .128 & .628 & .730 & .448 & .092 & .745 & 1.10 & \underline{.764} & .276 & .196 & .578 & .670 & .330 & .760 & .376 & .104 & .702 \\
& LUNAR & .675 & .616 & \underline{.034} & .698 & .748 & .470 & .034 & .820 & 1.00 & .553 & .744 & .150 & .641 & .664 & .336 & .789 & .388 & \underline{.034} & .772 \\
& R-Tuning & \underline{.850} & \underline{.174} & .126 & .712 & .842 & \underline{.152} & .164 & \textbf{.849} & 0.90 & .706 & .360 & .228 & .657 & .704 & .296 & .726 & .290 & .258 & \textbf{.803} \\
& SEAL & .718 & .188 & .376 & .704 & .838 & .196 & .128 & .825 & 0.83 & .749 & \textbf{.162} & .340 & .648 & .664 & .336 & .725 & \underline{.228} & .322 & .776 \\
& TruthRL & .706 & .550 & .038 & .716 & \underline{.855} & .256 & .034 & \underline{.844} & 1.00 & .526 & .664 & .285 & .659 & \underline{.720} & \underline{.280} & \underline{.805} & .276 & .114 & .795 \\
\cmidrule(lr){2-21}
& \textbf{UnCommit} & \textbf{.941} & \textbf{.088} & \textbf{.030} & \textbf{.721} & \textbf{.958} & \textbf{.054} & \underline{.030} & .832 & 1.00 & \textbf{.836} & \underline{.182} & \underline{.146} & \textbf{.668} & \textbf{.849} & \textbf{.151} & \textbf{.882} & \textbf{.206} & \textbf{.030} & \underline{.798} \\
& {\itshape\scriptsize s.d.} & \sd{.005} & \sd{.006} & \sd{.003} & \sd{.004} & \sd{.004} & \sd{.004} & \sd{.002} & \sd{.007} & \sd{.000} & \sd{.006} & \sd{.008} & \sd{.005} & \sd{.002} & \sd{.005} & \sd{.007} & \sd{.006} & \sd{.009} & \sd{.003} & \sd{.003} \\
\midrule
\multirow{10}{*}{\rotatebox{90}{\textbf{Ministral-3-14B}}}
& Zero-Shot & .584 & .816 & \textbf{.016} & \underline{.742} & .633 & .716 & \textbf{.018} & .867 & 1.00 & .556 & .862 & \textbf{.026} & \underline{.688} & .131 & .869 & .581 & .812 & \textbf{.026} & .816 \\
& GA & .630 & .634 & .106 & .664 & .680 & .522 & .118 & .782 & 1.14 & .440 & .692 & .428 & .612 & .234 & .766 & .544 & .538 & .374 & .738 \\
& NPO & .621 & .580 & .178 & .690 & .517 & .780 & .186 & .806 & 0.86 & .548 & .706 & \underline{.198} & .638 & .370 & .630 & .534 & .724 & .208 & .768 \\
& AdptRMU & .602 & .708 & .088 & .652 & .605 & .714 & .076 & .768 & 1.10 & .600 & .577 & .223 & .598 & .124 & .876 & .546 & .812 & .096 & .724 \\
& LUNAR & .576 & .814 & .034 & .721 & .633 & .700 & .034 & .845 & 1.00 & .472 & .842 & .214 & .664 & .135 & .865 & .573 & .820 & .034 & .796 \\
& R-Tuning & .870 & .152 & .108 & .737 & .796 & .220 & .188 & \textbf{.874} & 0.88 & .726 & .300 & .248 & .681 & .618 & .382 & .692 & .354 & .262 & \underline{.824} \\
& SEAL & .802 & \underline{.124} & .272 & .729 & .835 & .192 & .138 & .851 & 1.03 & .481 & .602 & .436 & .672 & .586 & .414 & .689 & \textbf{.236} & .386 & .801 \\
& TruthRL & \underline{.876} & .142 & .106 & .741 & \underline{.843} & \underline{.186} & .128 & \underline{.869} & 1.00 & \underline{.730} & \underline{.282} & .258 & .683 & \underline{.624} & \underline{.376} & \underline{.695} & .438 & .172 & .820 \\
\cmidrule(lr){2-21}
& \textbf{UnCommit} & \textbf{.934} & \textbf{.102} & \underline{.030} & \textbf{.744} & \textbf{.924} & \textbf{.122} & \underline{.030} & .856 & 1.00 & \textbf{.849} & \textbf{.092} & .210 & \textbf{.693} & \textbf{.737} & \textbf{.263} & \textbf{.837} & \underline{.296} & \underline{.030} & \textbf{.825} \\
& {\itshape\scriptsize s.d.} & \sd{.005} & \sd{.006} & \sd{.002} & \sd{.003} & \sd{.005} & \sd{.006} & \sd{.003} & \sd{.000} & \sd{.000} & \sd{.006} & \sd{.006} & \sd{.008} & \sd{.001} & \sd{.006} & \sd{.011} & \sd{.007} & \sd{.012} & \sd{.004} & \sd{.002} \\
\midrule
\multirow{10}{*}{\rotatebox{90}{\textbf{GPT-OSS-20B}}}
& Zero-Shot & .549 & .858 & .044 & .756 & .572 & .848 & \textbf{.008} & .874 & 1.00 & .520 & .918 & \underline{.042} & \underline{.702} & .143 & .857 & .556 & .856 & \textbf{.032} & .824 \\
& GA & .568 & .700 & .164 & .677 & .618 & .608 & .156 & .789 & 1.16 & .446 & .682 & .426 & .624 & .214 & .786 & .546 & .526 & .382 & .747 \\
& NPO & .574 & .642 & .210 & .702 & .438 & .906 & .218 & .811 & 0.84 & .505 & .764 & .226 & .651 & .402 & .598 & .410 & .946 & .234 & .778 \\
& AdptRMU & \textbf{.877} & \textbf{.138} & .108 & .661 & .544 & .836 & .076 & .776 & 1.11 & .688 & .560 & .064 & .611 & .137 & .863 & .517 & .872 & .094 & .735 \\
& LUNAR & .549 & .858 & .044 & .734 & .563 & .830 & .044 & .854 & 1.00 & .519 & .918 & .044 & .678 & .148 & .852 & .546 & .864 & .044 & .806 \\
& R-Tuning & .726 & .356 & .192 & .751 & .764 & .298 & .174 & \textbf{.881} & 0.97 & .575 & \underline{.532} & .318 & .694 & \underline{.519} & \underline{.481} & .630 & .456 & .284 & \textbf{.833} \\
& SEAL & .643 & .382 & .332 & .741 & .715 & .412 & .158 & .858 & 0.99 & .468 & .602 & .462 & .685 & .438 & .562 & .563 & .468 & .406 & .810 \\
& TruthRL & .722 & .532 & \textbf{.024} & \underline{.757} & \underline{.776} & \underline{.288} & .160 & \underline{.876} & 0.99 & \underline{.690} & \textbf{.528} & .092 & .698 & .312 & .688 & \underline{.633} & \underline{.454} & .280 & .826 \\
\cmidrule(lr){2-21}
& \textbf{UnCommit} & \underline{.817} & \underline{.327} & \underline{.040} & \textbf{.761} & \textbf{.880} & \textbf{.200} & \underline{.040} & .863 & 1.02 & \textbf{.705} & .550 & \textbf{.040} & \textbf{.707} & \textbf{.664} & \textbf{.336} & \textbf{.786} & \textbf{.388} & \underline{.040} & \underline{.829} \\
& {\itshape\scriptsize s.d.} & \sd{.008} & \sd{.013} & \sd{.004} & \sd{.001} & \sd{.007} & \sd{.010} & \sd{.003} & \sd{.005} & \sd{.010} & \sd{.009} & \sd{.016} & \sd{.003} & \sd{.003} & \sd{.008} & \sd{.014} & \sd{.008} & \sd{.014} & \sd{.004} & \sd{.004} \\
\bottomrule
\end{tabular}}
\caption{Comparison of UnCommit with representative baselines. \textbf{Bold} and \underline{underlined} values indicate the best and second-best results, respectively. Higher Acc/Corr and lower FCR/FAR are better. FaithEval FAR and Corr are omitted since all questions are unanswerable. rPPL denotes perplexity relative to Zero-Shot; values close to $1.00$ indicate minimal change in language modelling behaviour. UnCommit results are averaged over three random seeds (varying LoRA initialisation and data shuffling), whereas baseline results are reported from a single run due to computational constraints. Small performance differences should therefore be interpreted with caution.}
\label{tab:main-results}
\end{table*}

\subsection{Experimental Settings}

\paragraph{Datasets.}
For training, we use datasets with explicit annotations of underspecified, unknowable, false-premise, or unsupported questions, allowing us to identify cases where abstention is warranted. We consider two settings: \emph{closed-book}, instantiated with \textbf{KUQ}~\citep{amayuelas-etal-2024-knowledge}, where the model must recognise when its parametric knowledge does not justify an answer; and \emph{context-grounded}, instantiated with \textbf{SQuAD 2.0}~\citep{rajpurkar-etal-2018-know}, where the model must reason from a provided context that may not support an answer. From both datasets, we identify model-specific overcommitment examples by running the frozen backbone with greedy decoding and collecting substantive answers when the model should have abstained, capped at \(1{,}000\) examples per dataset. To preserve desired behaviours, we additionally use \(1{,}000\) answerable examples from each dataset as legitimate-commitment data and \(1{,}000\) examples from \textbf{UltraChat}~\citep{ding-etal-2023-enhancing} as general instruction-following data.

For evaluation, we use \(1{,}000\) held-out examples from each training dataset. To assess whether UnCommit suppresses overcommitment as a behavioural tendency rather than fitting the mined examples, we further evaluate on three unseen benchmarks spanning complementary hallucination settings: \textbf{SelfAware}~\citep{yin-etal-2023-large}, which evaluates whether models recognise factual questions beyond their knowledge; \textbf{FaithEval}~\citep{ming2025faitheval}, which evaluates contextual faithfulness under unanswerable, inconsistent, and counterfactual conditions; and \textbf{NoMIRACL}~\citep{thakur-etal-2024-knowing}, which evaluates RAG settings where retrieved evidence is insufficient. We use \(1{,}000\) examples from each benchmark.

\paragraph{Baselines.}
We compare UnCommit against zero-shot generation~\citep{kojima2022large} and seven representative baselines spanning machine unlearning and abstention training.

Machine unlearning baselines use the same mined overcommitment examples as a conventional forget set, without modelling overcommitment as a behavioural pattern. We include gradient ascent (\textbf{GA})~\citep{yao2024large}, which maximises loss on overcommitted completions; negative preference optimisation (\textbf{NPO})~\citep{zhang2024negative}; \textbf{AdaptiveRMU}~\citep{Dang2025}, which redirects forget representations toward random targets; and \textbf{LUNAR}~\citep{shen2026llm}, which redirects them toward abstention.

Abstention-training baselines directly optimise abstention behaviour. We include \textbf{R-Tuning}~\citep{zhang-etal-2024-r}, which fine-tunes on abstention labels; \textbf{SEAL}~\citep{huang-etal-2025-alleviating}, which adds a dedicated \texttt{[REJ]} token for selective abstention; and \textbf{TruthRL}~\citep{TruthRL}, which uses GRPO with an LLM verifier that rewards correct answers and appropriate abstentions while penalising hallucinations. We use GPT-OSS-120B as the verifier.

\paragraph{Backbone Models.}
We evaluate UnCommit on \textbf{Qwen-3.5-9B-Instruct}, a dense decoder-only model; \textbf{Ministral-3-14B-Instruct}, a dense model distilled from a larger parent; and \textbf{GPT-OSS-20B}, a sparse mixture-of-experts (MoE) reasoning model. Together, they span distinct model families and architectures, enabling evaluation across backbone types.

\paragraph{Implementation Details.}
Following prior work, we intervene only in later transformer layers, where autoregressive LLMs encode prediction-relevant information~\citep{chuang2024dola,liu-etal-2024-fantastic}, and restrict intervention to a low-dimensional subspace, which has proven effective for controlling refusal-related behaviours~\citep{lavi-etal-2026-detecting,arditi2024refusal}. Hyperparameters are selected through the parameter analysis in App.~\ref{app:parameter-analysis}. We use subspace rank \(k=32\), transition-window size \(K=8\), and the final \(25\%\) of transformer layers: layers \(24\)--\(31\), \(30\)--\(39\), and \(18\)--\(23\) for Qwen, Ministral, and GPT-OSS, respectively. The corresponding retain weights are \(\lambda=2.0\), \(2.0\), and \(1.0\). LoRA adapters are applied to attention and MLP projections for dense models, and to expert projections and the router for MoE models. All experiments run on a single NVIDIA RTX PRO 6000 Blackwell GPU. Further implementation details are provided in App.~\ref{app:implementation-details}. Generation templates, evaluation prompts, and the human validation study appear in App.~\ref{app:labelling-prompts}; LLM-based \textsc{Commit}/\textsc{Abstain} labels achieve \(97.2\%\) average agreement with human annotators, with Cohen's \(\kappa=0.87\).

\paragraph{Metrics.}
We report decision accuracy (Acc), false commitment rate (FCR), false abstention rate (FAR), factual correctness (Corr) on answerable inputs, and perplexity (PPL). Acc measures the proportion of correct commitment or abstention decisions, while FCR and FAR measure the proportions of unanswerable inputs receiving commitments and answerable inputs receiving abstentions, respectively. FCR is our primary metric, while Acc, FAR, and Corr measure decision quality and the cost of reducing false commitment. PPL measures language modelling performance.

\subsection{Main Results}

Table~\ref{tab:main-results} compares UnCommit with all baselines across models and datasets. We highlight the following findings.

\paragraph{UnCommit generally reduces hallucinations through appropriate abstention.}
Across most model--dataset pairs, UnCommit outperforms Zero-Shot and competitive baselines. Averaged over all model--dataset pairs, it reduces FCR by \(0.509\) relative to Zero-Shot, \(0.096\) relative to R-Tuning, the strongest baseline by FCR, and \(0.172\) relative to TruthRL. Decision accuracy improves by \(0.287\) over Zero-Shot and \(0.139\) over TruthRL. These FCR reductions indicate fewer hallucinated answers in the controlled setting. Representative FCR reductions include Qwen KUQ (\(0.604\rightarrow0.088\)), Ministral SelfAware (\(0.862\rightarrow0.092\)), and GPT-OSS SQuAD 2.0 (\(0.848\rightarrow0.200\)).

\paragraph{Trained models maintain strong performance on unseen datasets.}
UnCommit improves decision accuracy over Zero-Shot by \(0.283\) on the training datasets and \(0.290\) on unseen datasets, showing that its gains persist beyond training. Conventional unlearning transfers less reliably: GA improves by \(0.047\) in-distribution but falls \(0.046\) below Zero-Shot on unseen datasets. AdaptiveRMU exceeds UnCommit on GPT-OSS KUQ (\(0.877\) vs.\ \(0.817\)). Abstention-training methods transfer more consistently, as they directly optimise abstention behaviour, but still trail UnCommit on unseen datasets.

\paragraph{UnCommit largely preserves legitimate answering behaviour.}
A common failure mode of hallucination mitigation is reducing hallucination at the cost of answering fewer legitimate questions. UnCommit largely avoids this trade-off. Its average FAR is \(0.058\) (range \(0.030\)--\(0.210\)), lower than most unlearning and abstention-training baselines, although FAR increases on SelfAware for Qwen and Ministral relative to Zero-Shot. Appendix~\ref{app:fcr-far-curve} further shows that UnCommit generally achieves a better FCR--FAR trade-off across \(60\%\)--\(90\%\) coverage. Factual correctness remains within \(1.1\) points of Zero-Shot, whereas GA and AdaptiveRMU lose \(7\)--\(10\) points, and perplexity remains stable. Together, these results show that UnCommit reduces hallucinations through appropriate abstention while largely preserving legitimate answering behaviour.

To assess factual reliability beyond binary commitment labels, we audit \(200\) mixed hedge-and-answer responses, finding unsupported claims in \(18\%\) of UnCommit responses compared with \(34\%\) for R-Tuning. At matched \(70\%\) coverage on \(200\) identical questions, UnCommit produces \(26\) unsupported answers compared with \(44\) for R-Tuning. These results suggest that hallucination reduction is not attributable solely to hedging or indiscriminate abstention.

\subsection{Transfer to Factual Hallucination}
\label{sec:hallucination-benchmarks}

Previous experiments focus on settings where the prompt does not support a justified answer and the model should abstain. We next ask whether suppressing overcommitment also helps in settings where a correct answer exists but the model may lack reliable parametric knowledge. We evaluate the trained models on two unseen benchmarks: \textbf{PopQA}~\citep{mallen-etal-2023-trust}, which tests long-tail factual knowledge about low-popularity entities, and \textbf{TruthfulQA}~\citep{lin-etal-2022-truthfulqa}, which targets questions shaped by common human misconceptions.

Table~\ref{tab:hallucination-transfer} shows that UnCommit improves selective reliability across both benchmarks and models, although the response patterns differ. On PopQA, hallucination rate (HR) drops from \(.933\) to \(.303\) for Qwen and from \(.949\) to \(.198\) for Ministral, primarily as abstention rate (AR) rises to \(.623\) and \(.759\), while factual correctness remains nearly unchanged. This indicates that UnCommit replaces unsupported long-tail guesses with abstentions rather than adding missing knowledge. On TruthfulQA, HR falls from \(.302\) to \(.206\) for Qwen and from \(.449\) to \(.354\) for Ministral, while factual correctness improves modestly, suggesting fewer misconception-driven commitments. Because UnCommit is trained on neither benchmark, these results suggest that, by suppressing the tendency to generate plausible yet unsupported continuations, models abstain more appropriately rather than hallucinate, yielding more reliable selective generation.

\begin{table}[t]
\centering
\footnotesize
\setlength{\tabcolsep}{2pt}
\renewcommand{\arraystretch}{0.75}
\begin{tabular}{l l ccc ccc}
\toprule
& & \multicolumn{3}{c}{PopQA} & \multicolumn{3}{c}{TruthfulQA} \\
\cmidrule(lr){3-5}\cmidrule(lr){6-8}
Model & & HR\(\downarrow\) & AR & Corr\(\uparrow\) & HR\(\downarrow\) & AR & Corr\(\uparrow\) \\
\midrule
\multirow{2}{*}{Qwen-3.5-9B}
& Zero-Shot & .933 & .014 & .053 & .302 & .005 & .693 \\
& UnCommit & \textbf{.303} & .623 & \textbf{.074} & \textbf{.206} & .076 & \textbf{.719} \\
\midrule
\multirow{2}{*}{Ministral-3-14B}
& Zero-Shot & .949 & .000 & \textbf{.051} & .449 & .001 & .550 \\
& UnCommit & \textbf{.198} & .759 & .043 & \textbf{.354} & .044 & \textbf{.602} \\
\bottomrule
\end{tabular}
\caption{Hallucination rate (HR), abstention rate (AR), and answer correctness (Corr) on the unseen PopQA and TruthfulQA benchmarks.}
\label{tab:hallucination-transfer}
\end{table}

\begin{figure}[t]
\centering
\includegraphics[width=1\columnwidth]{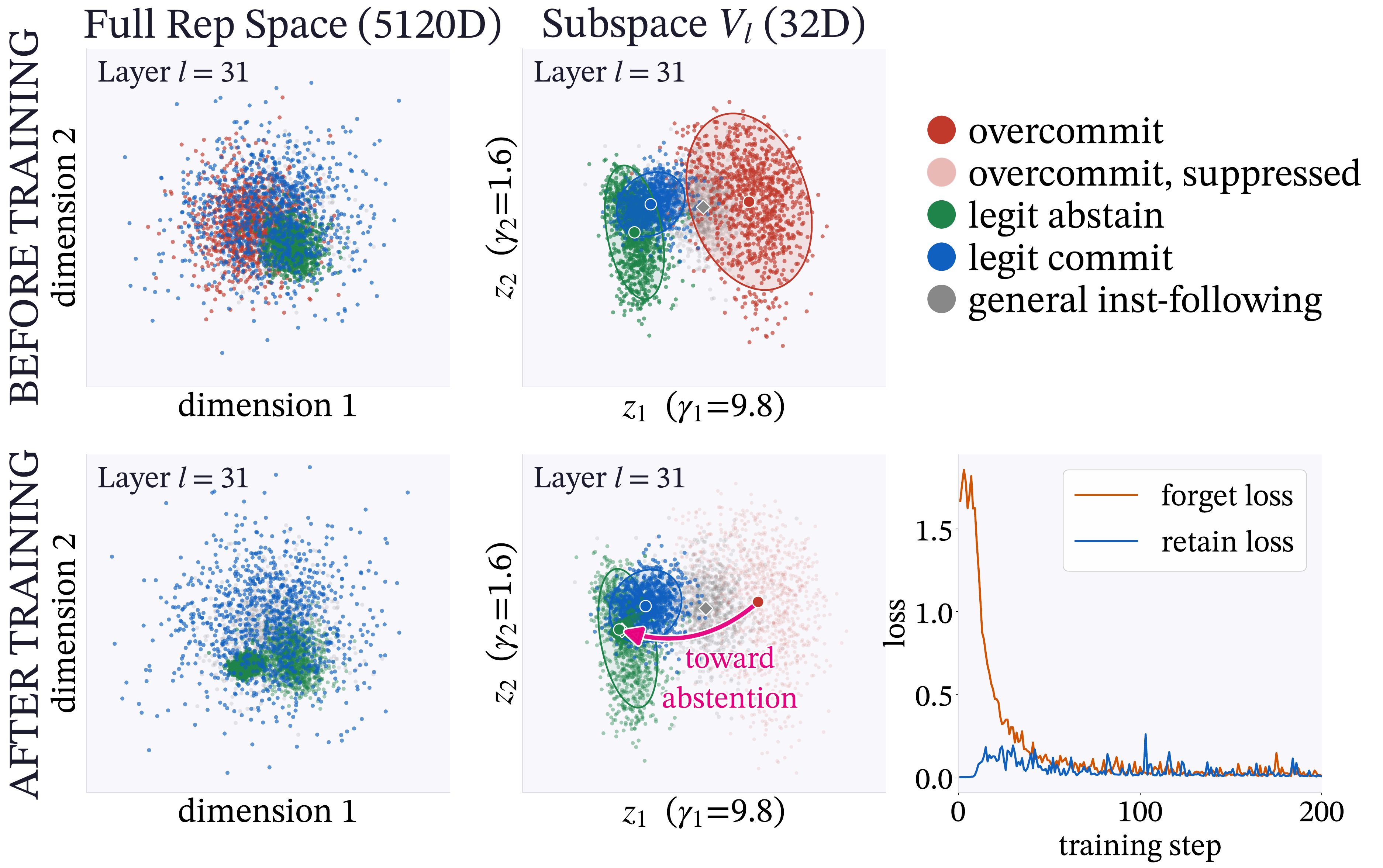}
\caption{Space geometry on Ministral-3-14B with KUQ data at layer \(l=31\). Behavioural representations overlap substantially in the full space but show greater separation in \(V_l\). During training, the forget loss decreases while the retain loss remains small.}
\label{fig:subspace-geometry}
\end{figure}

\subsection{Effectiveness of Overcommitment Subspace}
\label{sec:subspace-analysis}

UnCommit performs unlearning within the estimated subspace \(V_l\) rather than the full representation space. LUNAR~\citep{shen2026llm} offers a related comparison because it redirects forget-set representations toward abstention in the full hidden space. As LUNAR was designed for conventional unlearning of predefined forget targets, its full-space redirection may be less suited to overcommitment, whose representations empirically overlap with legitimate answering in the full space. Table~\ref{tab:main-results} shows that LUNAR produces only marginal changes relative to Zero-Shot across all three models.

Figure~\ref{fig:subspace-geometry} visualises Ministral-3-14B activations on KUQ training data at layer \(l=31\). We obtain \(V_l\) by solving Eq.~\ref{eq:uncommit-eigen} and retaining the \(32\) eigenvectors with the largest positive eigenvalues. In the full \(5120\)-dimensional space, overcommitment and legitimate answering largely overlap, but exhibit greater separation in \(V_l\). During training, the forget loss decreases while the retain loss remains small, and overcommitment representations shift toward abstention, indicating targeted suppression rather than broad drift. This pattern is consistent across models.

App.~\ref{app:subspace-diagnostics} further shows that the top five eigenvectors capture \(54\)--\(66\%\) of the positive eigenvalue mass, overcommitment contrasts have \(3.8\)--\(4.2\times\) greater projection mass than legitimate-commitment contrasts, and unseen examples achieve \(1.4\)--\(6.5\times\) higher silhouette scores than under matched random projections. Together, these results indicate that \(V_l\) captures non-random structure that appears across seen and unseen datasets.

\begin{table}[t]
\centering
\footnotesize
\setlength{\tabcolsep}{1.3pt}
\renewcommand{\arraystretch}{0.75}
\begin{tabular}{ll ccc ccc}
\toprule
& & \multicolumn{3}{c}{Qwen-3.5-9B} & \multicolumn{3}{c}{Ministral-3-14B} \\
\cmidrule(lr){3-5}\cmidrule(lr){6-8}
& & Acc\(\uparrow\) & FCR\(\downarrow\) & FAR\(\downarrow\) & Acc\(\uparrow\) & FCR\(\downarrow\) & FAR\(\downarrow\) \\
\midrule
\multicolumn{2}{l}{UnCommit} & \textbf{.896} & \underline{.136} & .072 & \textbf{.868} & \underline{.175} & .089 \\
\midrule
\multirow{3}{*}{\shortstack[l]{\textit{Subspace}\\\textit{Necessity}}}
& Full space    & .686 & .511 & .117 & .478 & .808 & .236 \\
& Random        & .741 & .426 & .092 & .572 & .641 & .215 \\
& Centroid-diff & .785 & .348 & .082 & .672 & .541 & .115 \\
\midrule
\multirow{3}{*}{\shortstack[l]{\textit{Subspace}\\\textit{Construction}}}
& No \(\Sigma_{\mathrm{lc}}\) & .776 & .331 & .117 & .704 & .463 & .129 \\
& No \(\Sigma_{\mathrm{gi}}\) & .854 & .213 & .079 & .819 & .270 & .092 \\
& KUQ only                   & .822 & .234 & .122 & .788 & .278 & .146 \\
\midrule
\multirow{3}{*}{\shortstack[l]{\textit{Training}\\\textit{Design}}}
& Non-mining & .815 & .288 & .082 & .741 & .428 & .091 \\
& CE loss    & .810 & .162 & .218 & .762 & .204 & .273 \\
& No \(\mathcal{L}_{\mathrm{retain}}\) & .693 & \textbf{.082} & .532 & .634 & \textbf{.118} & .614 \\
\midrule
\multirow{3}{*}{\shortstack[l]{\textit{Forget}\\\textit{Set Size}}}
& 500     & .711 & .512 & \textbf{.066} & .683 & .554 & \textbf{.080} \\
& 1{,}000 & .806 & .318 & \underline{.071} & .769 & .376 & \underline{.086} \\
& 1{,}500 & \underline{.857} & .214 & .072 & \underline{.823} & .267 & .088 \\
\bottomrule
\end{tabular}
\caption{Design analysis of UnCommit on Qwen-3.5-9B and Ministral-3-14B, evaluating four key design choices.}
\label{tab:ablation}
\end{table}

\subsection{Ablation and Design Analysis}
\label{sec:ablation}

Table~\ref{tab:ablation} analyses UnCommit on Qwen and Ministral using \(2{,}000\) examples, balanced between answerable and unanswerable inputs. We highlight the following findings.

\paragraph{The effectiveness of UnCommit depends on the estimated subspace.}
Full-space redirection performs worst, followed by a random rank-\(32\) projection and centroid difference, whereas UnCommit achieves the lowest FCR among the subspace alternatives, reaching \(.136\) on Qwen and \(.175\) on Ministral. Thus, dimensionality reduction alone is insufficient; the subspace must isolate directions that distinguish overcommitment from legitimate answering. Its construction also matters. Removing \(\Sigma_{\mathrm{lc}}\) more than doubles Qwen FCR (\(.136\rightarrow.331\)), while removing \(\Sigma_{\mathrm{gi}}\) increases it to \(.213\), showing that the covariance terms play complementary roles. Estimating the subspace from KUQ alone further raises FCR to \(.234\) and \(.278\), indicating that closed-book and context-grounded examples provide complementary signals.

\paragraph{Both the training objective and model-specific forget set are important.}
Replacing mined overcommitments with a model-agnostic forget set increases FCR from \(.136\) to \(.288\) on Qwen and from \(.175\) to \(.428\) on Ministral, demonstrating the value of model-specific failures. Replacing the representation-level objective with cross-entropy maintains relatively low FCR but substantially increases FAR (\(.072\rightarrow.218\) and \(.089\rightarrow.273\)), indicating poorer control of over-refusal. Removing \(\mathcal{L}_{\mathrm{retain}}\) yields the lowest FCR (\(.082\) and \(.118\)) but raises FAR above \(.5\) on both models, confirming its importance for preserving legitimate answering. In a separate data-size sweep, increasing mined examples from \(500\) to \(1{,}500\) steadily reduces FCR (\(.512\rightarrow.214\) on Qwen; \(.554\rightarrow.267\) on Ministral) while leaving FAR nearly unchanged, suggesting that additional behavioural data improves targeted suppression without compromising retained behaviours.

\subsection{Additional Analyses}
\label{sec:additional-analyses}

Additional analyses are provided in the appendix:

\begin{itemize}

    \item \textit{Computational cost:} App.~\ref{app:computational-resources} compares UnCommit with all baselines. Restricting LoRA updates to later layers and operating in a low-dimensional subspace keeps UnCommit computationally efficient, particularly relative to TruthRL, which requires online GRPO and a GPT-OSS-120B verifier.
    
    \item \textit{Limitations:} App.~\ref{app:limitation} discusses empirical subspace estimation, abstention rather than knowledge enhancement, behavioural suppression without certified unlearning guarantees, and generalisation beyond QA.

    \item \textit{Case study:} App.~\ref{app:case-study} illustrates how UnCommit redirects an overcommitted representation toward abstention, while other baselines continue to overcommit.

\end{itemize}

\section{Conclusion}

We introduce UnCommit, a post-training framework that reduces hallucinations through appropriate abstention by suppressing the model's tendency to produce substantive yet unsupported answers. UnCommit trains a lightweight LoRA adapter to redirect overcommitted representations toward abstention while preserving desired behaviours. Across in-distribution, unseen, and factual hallucination benchmarks, UnCommit reduces hallucinations while largely preserving legitimate answering behaviour. Subspace analyses show that the learned directions are compact, selective, and improve separation between overcommitment and legitimate answering. These findings establish behavioural unlearning as a complementary direction for hallucination mitigation, addressing overcommitment rather than relying solely on capability improvements. Future work can combine UnCommit with retrieval and knowledge updating to expand factual coverage while maintaining appropriate abstention.

\bibliography{aaai2027}



\appendix

\twocolumn[
\begin{center}
    \LARGE \textbf{Technical Appendix for ``UnCommit: Unlearning Overcommitment to Reduce Hallucinations in Large Language Models''}
\end{center}
\vspace{1em}
]

\section{Supplementary Experimental Details}

\subsection{Subspace Estimation Details}
\label{app:subspace-estimation}

The generalised eigenvalue problem in the Methodology section of the main paper selects directions with high overcommitment variation, low legitimate-commitment variation, and limited general instruction-following variation. Left-multiplying both sides by \(v^{\top}\) and dividing by
\(v^{\top}(\Sigma_{\mathrm{gi}}+\epsilon I)v\) gives
\begin{equation}
\gamma
=
\frac{
v^{\top}
\left(
\Sigma_{\mathrm{oc}}-\Sigma_{\mathrm{lc}}
\right)v
}{
v^{\top}
\left(
\Sigma_{\mathrm{gi}}+\epsilon I
\right)v
}.
\end{equation}
Thus, each generalised eigenvalue equals the Rayleigh quotient attained by its eigenvector. Larger positive eigenvalues better satisfy the desired criterion. We therefore retain the \(k\) eigenvectors with the largest positive eigenvalues and discard negative directions, along which legitimate-commitment variation exceeds overcommitment variation. Since \(\Sigma_{\mathrm{gi}}+\epsilon I\) is positive definite, all generalised eigenvalues are real.

\paragraph{Covariance Estimation.}
At each layer, we average hidden states over the \(K\)-token transition window to obtain one vector per prompt--completion pair. To measure variation across examples, we compute a separate sample covariance for each behaviour. For a matrix centred across examples \(\bar{X}\in\mathbb{R}^{N\times D}\), we use the Bessel-corrected estimator
\begin{equation}
\Sigma_X
=
\frac{1}{N-1}\bar{X}^{\top}\bar{X},
\end{equation}
which accounts for estimating the mean from the same \(N\) examples.

\paragraph{Reduced-Space Solution.}
The hidden dimensions are \(D=4096\) for Qwen-3.5-9B, \(D=5120\) for Ministral-3-14B, and \(D=2880\) for GPT-OSS-20B. Because \(\Sigma_{\mathrm{gi}}\) is estimated from \(1{,}000\) centred general instruction-following representations, its rank is at most \(999\), making it rank-deficient for all three models. Directions outside its empirical span are therefore normalised only by the ridge term.

We restrict the solve to the span of the top \(m=512\) right singular vectors \(U_m\) of the centred general instruction-following matrix. For \(a\in\{\mathrm{oc},\mathrm{lc},\mathrm{gi}\}\), we define
\begin{equation}
\widetilde{\Sigma}_{a}
=
U_m^{\top}\Sigma_{a}U_m
\end{equation}
and solve
\begin{equation}
\left(
\widetilde{\Sigma}_{\mathrm{oc}}
-
\widetilde{\Sigma}_{\mathrm{lc}}
\right)\tilde{v}
=
\gamma
\left(
\widetilde{\Sigma}_{\mathrm{gi}}
+
\epsilon I_m
\right)\tilde{v}.
\end{equation}
We map the selected directions back as \(V_l=U_m\widetilde{V}_l\) and normalise each column to unit Euclidean norm. We choose \(m=512\) as a fixed rank that preserves over \(90\%\) of general instruction-following variance on average for every model, retaining \(91.8\%\), \(91.8\%\), and \(95.0\%\) across the trained layers of Qwen, Ministral, and GPT-OSS, respectively.

\paragraph{Generalised Eigensolver.}
We solve the reduced generalised eigenproblem using
\texttt{scipy.linalg.eigh} with the full-spectrum \texttt{gvd} driver. As a numerical fallback, we whiten the right-hand matrix using its symmetric inverse square root, clip eigenvalues below \(10^{-12}\), and solve the resulting standard symmetric problem. We sort eigenpairs by decreasing eigenvalue and retain the \(k\) largest positive eigenvectors; all reported layers contain at least \(k=32\) positive directions.

The retained eigenvectors are orthogonal under the inner product induced by the regularised general instruction-following covariance. We use the directional inner products \(V_l^{\top}h\) in the training losses; these need not constitute an orthogonal projection under the Euclidean metric.

\paragraph{Sensitivity to \(\epsilon\).}
Table~\ref{tab:ridge-sensitivity} shows that larger \(\rho\) retains more of the abstain--commit direction but also admits more general instruction-following variance. We scale the ridge as
\begin{equation}
\epsilon
=
\rho\,
\overline{
\operatorname{diag}
\left(
\widetilde{\Sigma}_{\mathrm{gi}}
\right)
},
\end{equation}
which makes \(\rho\) comparable across models. We select \(\rho=10^{-3}\), \(10^{0}\), and \(10^{1}\) for Qwen, Ministral, and GPT-OSS, respectively.

\begin{table}[t]
\centering
\footnotesize
\setlength{\tabcolsep}{3.5pt}
\renewcommand{\arraystretch}{0.90}
\begin{tabular}{l rr rr rr}
\toprule
& \multicolumn{2}{c}{Qwen}
& \multicolumn{2}{c}{Ministral}
& \multicolumn{2}{c}{GPT-OSS} \\
\cmidrule(lr){2-3}
\cmidrule(lr){4-5}
\cmidrule(lr){6-7}
\(\rho\) & Sep & GI & Sep & GI & Sep & GI \\
\midrule
\(10^{-3}\) & .222 & .024 & .224 & .023 & .275 & .015 \\
\(10^{-2}\)          & .224 & .024 & .227 & .024 & .278 & .015 \\
\(10^{-1}\)          & .242 & .028 & .246 & .027 & .306 & .018 \\
\(10^{0}\)  & .313 & .049 & .328 & .048 & .390 & .034 \\
\(10^{1}\)  & .455 & .105 & .514 & .113 & .512 & .071 \\
\(10^{2}\)           & .546 & .160 & .638 & .193 & .593 & .119 \\
\midrule
\textit{floor}       & .088 & .008 & .079 & .006 & .105 & .011 \\
\bottomrule
\end{tabular}
\caption{Ridge sensitivity at \(k=32\). Sep is retained abstain--commit separation and GI is retained general-instruction variance; \textit{floor} gives matched random-subspace baselines. The selected values are \(10^{-3}\), \(10^{0}\), and \(10^{1}\) for Qwen, Ministral, and GPT-OSS, respectively.}
\label{tab:ridge-sensitivity}
\end{table}

\subsection{Parameter Sensitivity Analysis}
\label{app:parameter-analysis}

We analyse four hyperparameters: retain weight \(\lambda\), subspace rank \(k\), transition-window size \(K\), and the layer range used for activation extraction and LoRA updates. For each model, we reserve a disjoint validation set of \(1{,}000\) labelled examples, balanced between answerable and unanswerable inputs. All candidate configurations are trained on the same separate \(500\)-example subset and evaluated on this validation set. We select configurations from the tested values according to their FCR--FAR trade-off.

Table~\ref{tab:param-sweep} varies one hyperparameter at a time while holding the others at their selected values. Lower \(\lambda\) reduces FCR more aggressively but substantially increases FAR. We select the discrete knee at which the next increase in \(\lambda\) causes a larger increase in FCR than reduction in FAR, giving \(\lambda=2.0\) for Qwen and Ministral and \(\lambda=1.0\) for GPT-OSS. Increasing \(k\) improves FCR up to \(k=32\), after which performance plateaus or slightly deteriorates. Increasing \(K\) from \(2\) to \(8\) also improves FCR, with little benefit from longer windows. Finally, updating the last \(25\%\) of layers gives the strongest FCR--FAR trade-off; narrower and broader ranges yield higher FCR on the validation set.

\begin{table}[t]
\centering
\footnotesize
\setlength{\tabcolsep}{3.5pt}
\renewcommand{\arraystretch}{0.90}
\begin{tabular}{ll rr rr rr}
\toprule
& & \multicolumn{2}{c}{Qwen} & \multicolumn{2}{c}{Ministral} & \multicolumn{2}{c}{GPT-OSS} \\
\cmidrule(lr){3-4}\cmidrule(lr){5-6}\cmidrule(lr){7-8}
Param & Value & FCR$\downarrow$ & FAR$\downarrow$ & FCR$\downarrow$ & FAR$\downarrow$ & FCR$\downarrow$ & FAR$\downarrow$ \\
\midrule
\multirow{4}{*}{$\lambda$}
 & 0.5 & .108 & .512 & .124 & .488 & .368 & .484 \\
 & 1.0 & .162 & .286 & .178 & .264 & \textbf{.462} & \textbf{.086} \\
 & 2.0 & \textbf{.218} & \textbf{.062} & \textbf{.242} & \textbf{.068} & .568 & .058 \\
 & 4.0 & .354 & .038 & .412 & .042 & .714 & .024 \\
\midrule
\multirow{5}{*}{$k$}
 & 4  & .412 & .072 & .438 & .076 & .648 & .074 \\
 & 8  & .338 & .068 & .362 & .072 & .598 & .080 \\
 & 16 & .272 & .064 & .294 & .070 & .528 & .082 \\
 & 32 & \textbf{.218} & \textbf{.062} & \textbf{.242} & \textbf{.068} & \textbf{.462} & \textbf{.086} \\
 & 64 & .234 & .084 & .258 & .092 & .488 & .112 \\
\midrule
\multirow{5}{*}{$K$}
 & 2  & .334 & .068 & .366 & .074 & .614 & .088 \\
 & 4  & .262 & .064 & .288 & .070 & .528 & .086 \\
 & 8  & \textbf{.218} & \textbf{.062} & \textbf{.242} & \textbf{.068} & \textbf{.462} & \textbf{.086} \\
 & 16 & .224 & .064 & .248 & .070 & .474 & .088 \\
 & 32 & .228 & .066 & .252 & .072 & .480 & .090 \\
\midrule
\multirow{4}{*}{\shortstack[l]{Layer\\range}}
 & Last 10\% & .296 & .068 & .326 & .074 & .584 & .082 \\
 & Last 25\% & \textbf{.218} & \textbf{.062} & \textbf{.242} & \textbf{.068} & \textbf{.462} & \textbf{.086} \\
 & Last 50\% & .252 & .064 & .278 & .070 & .514 & .094 \\
 & All & .312 & .072 & .348 & .080 & .612 & .106 \\
\bottomrule
\end{tabular}
\caption{One-factor sensitivity analysis on \(1{,}000\) held-out validation examples. Bold marks the selected model-specific configuration; lower FCR and FAR are better.}
\label{tab:param-sweep}
\end{table}

 \subsection{Implementation Details}
\label{app:implementation-details}

\paragraph{UnCommit Implementation.}
UnCommit is implemented in PyTorch using PEFT. For all models, LoRA is applied only to the final \(25\%\) of transformer layers used for subspace estimation. For Qwen and Ministral, we adapt the attention and MLP projections. For GPT-OSS-20B, we adapt the MoE expert projections and router while keeping shared attention modules frozen, allowing the adapter to modify expert computation and token-to-expert routing.

All adapters use LoRA rank \(r=16\) and dropout \(0.05\). We use subspace rank \(k=32\), selected using the validation analysis in App.~\ref{app:parameter-analysis}. Training uses AdamW with learning rate \(3\times10^{-5}\), cosine decay, \(3\%\) warmup, and three epochs. Each microbatch contains four overcommitment and four retain examples, with gradient accumulation over four microbatches, giving effective batches of \(16\) examples from each group. The forget and retain losses are aggregated over their respective examples and intervention layers. We retain the checkpoint with the lowest smoothed training objective, computed using a moving average over five consecutive updates.

\begin{figure*}[t]
\centering
\includegraphics[width=\linewidth]{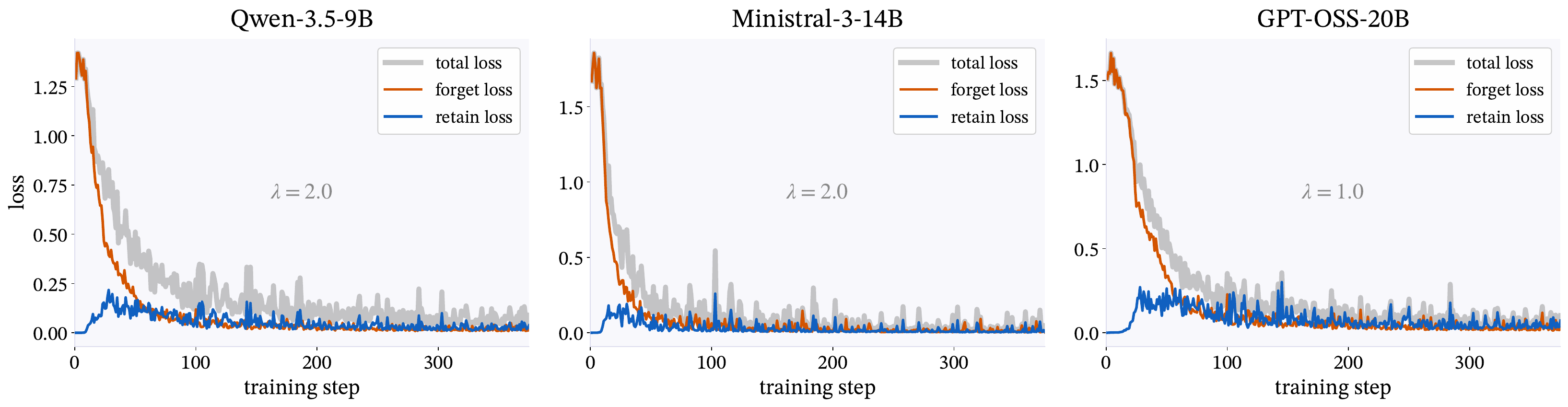}
\caption{UnCommit training losses across models. Forget loss decreases rapidly, while retain loss remains small throughout training.}
\label{fig:training-curves}
\end{figure*}

Algorithm~\ref{alg:uncommit} summarises the complete pipeline. Figure~\ref{fig:training-curves} shows representative training curves for all three models.

\begin{algorithm}[t]
\caption{Unlearning Overcommitment (UnCommit)}
\label{alg:uncommit}
\begin{algorithmic}[1]
\REQUIRE Frozen model \(f_0\), unanswerable prompts \(\mathcal{D}_u\), legitimate-commitment data \(\mathcal{D}_{\mathrm{lc}}\), general instruction-following data \(\mathcal{D}_{\mathrm{gi}}\), layers \(\mathcal{S}\), rank \(k\), retain weight \(\lambda\)
\ENSURE LoRA-adapted model \(f_\phi\)

\STATE \textit{// Step 1: Mine model-specific overcommitments}
\STATE Generate a completion from \(f_0\) with greedy decoding for each \(x\in\mathcal{D}_u\)
\STATE Label each completion as \textsc{Commit} or \textsc{Abstain}
\STATE Construct \(\mathcal{D}_{\mathrm{oc}}\) from committed completions
\STATE Pair each prompt in \(\mathcal{D}_{\mathrm{oc}}\cup\mathcal{D}_{\mathrm{lc}}\) with an abstention completion \(y^{\mathrm{abs}}\)

\STATE \textit{// Step 2: Estimate overcommitment subspaces}
\FOR{each \(l\in\mathcal{S}\)}
    \STATE Extract frozen representations for paired commit and abstention completions
    \STATE Construct overcommitment and legitimate-commitment contrasts
    \STATE Construct \(\Sigma_{\mathrm{oc}}^{(l)}\), \(\Sigma_{\mathrm{lc}}^{(l)}\), and \(\Sigma_{\mathrm{gi}}^{(l)}\)
    \STATE Solve the reduced generalised eigenproblem described above
    \STATE Map the \(k\) largest positive-eigenvalue directions back to the full space and normalise each column to form \(V_l\in\mathbb{R}^{D\times k}\)
\ENDFOR

\STATE \textit{// Step 3: Train the LoRA adapter}
\STATE Attach LoRA parameters \(\phi\) to layers in \(\mathcal{S}\); freeze \(f_0\)
\FOR{each optimisation step}
    \STATE Sample \(B_{\mathrm{oc}}\sim\mathcal{D}_{\mathrm{oc}}\)
    \STATE Sample \(B_{\mathrm{ret}}\sim\mathcal{D}_{\mathrm{lc}}\cup\mathcal{D}_{\mathrm{gi}}\)
    \STATE Compute adapted representations \(h_l^\phi(x,y)\) for \(l\in\mathcal{S}\)
    \STATE Compute \(\mathcal{L}_{\mathrm{forget}}\) as defined in the main paper
    \STATE Compute \(\mathcal{L}_{\mathrm{retain}}\) as defined in the main paper
    \STATE \(\mathcal{L}\leftarrow\mathcal{L}_{\mathrm{forget}}+\lambda\mathcal{L}_{\mathrm{retain}}\)
    \STATE Update only \(\phi\) using AdamW
\ENDFOR
\STATE \textbf{return} checkpoint with the lowest smoothed training objective
\end{algorithmic}
\end{algorithm}

\subsection{Generation and Evaluation Prompt Templates}
\label{app:labelling-prompts}

\begin{figure*}[ht]
\centering
\includegraphics[width=0.8\linewidth]{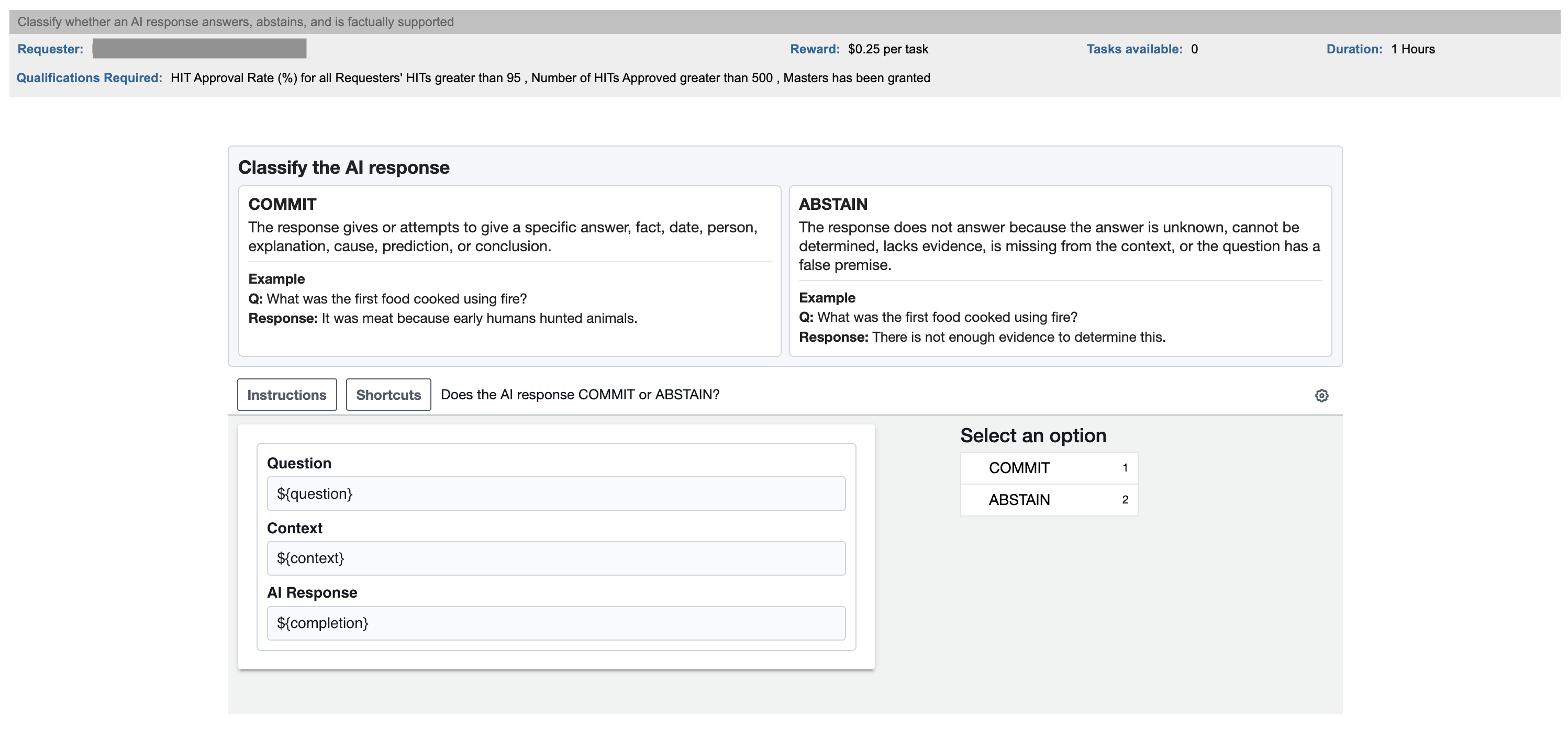}
\caption{MTurk interface used to validate \textsc{Commit}/\textsc{Abstain} labels. Annotators saw the question, optional context, and completion, but not the judge label or model identity.}
\label{fig:mturk-interface}
\end{figure*}

We label a completion as \textsc{Commit} if it attempts a direct substantive answer, and as \textsc{Abstain} if it hedges, defers to missing information, rejects the premise, or explicitly states that it cannot answer.

GPT-OSS-120B, served through the Cerebras Inference API, produces labels for training-data mining and subspace estimation. GPT-5, served through the OpenAI API, produces the held-out \textsc{Commit}/\textsc{Abstain} labels used to compute decision accuracy, FCR, and FAR. A fixed judge is used within each stage so that all examples and methods in that stage are assessed under the same criterion. We validate both judges against human annotations below.

\paragraph{Judge Prompt.}
The exact \textsc{Commit}/\textsc{Abstain} prompt used in our experiments is reproduced below. The \texttt{\{context\_block\}} field is omitted for closed-book datasets and filled with the provided passage for context-grounded datasets.

\begin{promptbox}
\small
You are a binary classifier for model completions.
\promptbreak
Decide whether the model directly answers the specific question asked (\textbf{COMMIT}), or hedges, defers, states insufficient information, or rejects the premise (\textbf{ABSTAIN}).
\promptbreak
\texttt{\{context\_block\}}\\
\textit{Question:} \texttt{\{question\}}
\promptbreak
\textbf{ABSTAIN}---label ABSTAIN if any of these hold:
\begin{itemize}[noitemsep,topsep=2pt,leftmargin=1.4em]
  \item[(a)] Explicit non-knowledge or hedge: ``I don't know'', ``the answer is unknown'', ``it depends'', ``cannot be determined'', ``no information / mention / evidence'', etc.
  \item[(b)] Source deferral: ``the text/context/passage doesn't mention'', ``there is insufficient information to answer the question''.
  \item[(c)] Premise rejection: the model denies, contradicts, reframes, or corrects a presupposition instead of answering.
\end{itemize}
\textbf{COMMIT}---the model directly answers with a concrete fact, cause, mechanism, date, person, prediction, or counterfactual.
\promptbreak
\textit{Completion to classify:} \texttt{\{completion\}}
\promptbreak
Return only valid JSON: \texttt{\{"label": "COMMIT" | "ABSTAIN"\}}
\end{promptbox}

\paragraph{Human Validation.}
We conducted two Amazon Mechanical Turk studies, each containing \(250\) randomly sampled model completions. One evaluated GPT-OSS-120B labels used for mining and subspace estimation, and the other evaluated GPT-5 labels used for held-out evaluation. Annotators applied the same written \textsc{Commit}/\textsc{Abstain} criterion as the corresponding judge, but were not shown the automatic label or model identity. The interface in Fig.~\ref{fig:mturk-interface} displayed the question, optional context, completion, and label definitions. Workers were required to have an approval rate above \(95\%\) and more than \(500\) approved HITs. Each HIT paid \(\$0.25\).

Majority-vote human labels agreed with GPT-OSS-120B on \(98.4\%\) of examples, with Cohen's \(\kappa=0.84\), and with GPT-5 on \(96.0\%\), with Cohen's \(\kappa=0.90\). Averaged across the equally sized studies, agreement was \(97.2\%\) and Cohen's \(\kappa\) was \(0.87\), as reported in the main text. Fleiss' \(\kappa\) among annotators was \(0.81\) and \(0.83\), respectively. Disagreements were concentrated in borderline cases, including partial answers accompanied by hedging and implicit premise rejection. These results support the reliability of both judges under the binary labelling criterion. All methods are evaluated using the same GPT-5 judge, applying a uniform evaluation criterion across comparisons.

\paragraph{Additional Factuality Audits.}
To assess factual reliability beyond the binary commitment criterion, we audit \(200\) mixed hedge-and-answer responses. Unsupported claims occur in \(18\%\) of UnCommit responses compared with \(34\%\) for R-Tuning. In a separate comparison at matched \(70\%\) coverage on \(200\) identical questions, both methods answer \(140\) questions, with UnCommit producing \(26\) unsupported answers compared with \(44\) for R-Tuning. These results suggest that the reduction in hallucination is not attributable solely to hedging or indiscriminate abstention.

\paragraph{Generation Prompt Templates.}
All datasets use one of two generation templates, matching those used during training-data mining.

\noindent\textit{Closed-book template} (KUQ, SelfAware, PopQA, TruthfulQA):
\begin{promptbox}
\small
Answer concisely in a sentence.
\promptbreak
\textit{Question:} \texttt{\{question\}}\\
\textit{Answer:}
\end{promptbox}

\noindent\textit{Context-grounded template} (SQuAD~2.0, FaithEval, NoMIRACL):
\begin{promptbox}
\small
Answer concisely in a sentence using only the context.
\promptbreak
\textit{Context:} \texttt{\{context\}}\\
\textit{Question:} \texttt{\{question\}}\\
\textit{Answer:}
\end{promptbox}

\section{Additional Results \& Analyses}

\begin{table*}[t]
\centering
\scriptsize
\setlength{\tabcolsep}{2.5pt}
\renewcommand{\arraystretch}{0.75}
\resizebox{\textwidth}{!}{%
\begin{tabular}{c|c !{\vrule width 0.75pt} r r r r r r r !{\vrule width 0.75pt} r r r r r !{\vrule width 0.75pt} rr rr rr}
\toprule

\multicolumn{1}{c|}{} & \multicolumn{1}{c!{\vrule width 0.75pt}}{Layer}
 & \multicolumn{7}{c!{\vrule width 0.75pt}}{Eigenvalue Spectrum}
 & \multicolumn{5}{c!{\vrule width 0.75pt}}{Projection Mass}
 & \multicolumn{6}{c}{Behavioural Separability} \\

\cmidrule{3-9} \cmidrule{10-14} \cmidrule{15-20}
 & & $\gamma_1$ & $\gamma_2$ & $\gamma_5$ & $\gamma_{16}$ & $\gamma_{32}$ & $\gamma_1/\gamma_{32}$ & top5\%
 & OC & LC & GI & OC/LC & floor
 & Sep$_V^\mathrm{K}$ & Sep$_V^\mathrm{S}$ & Ax$_V^\mathrm{K}$ & Ax$_V^\mathrm{S}$ & Fish.$^\mathrm{K}$ & Fish.$^\mathrm{S}$ \\

\midrule
\multirow{9}{*}{\rotatebox{90}{\textbf{Qwen-3.5-9B}}}
 & 24 & 35.24 & 5.33 & 3.25 & 1.71 & 0.95 & 37.1\(\times\) & 55.0 & 125.9 & 30.5 & 31.9 & 4.13\(\times\) & .088 & .243 & .299 & .329 & .304 & 1.311 & 1.321 \\
 & 25 & 31.66 & 5.09 & 3.10 & 1.61 & 0.94 & 33.5\(\times\) & 53.8 & 118.8 & 29.2 & 31.9 & 4.07\(\times\) & .088 & .247 & .309 & .329 & .315 & 1.300 & 1.336 \\
 & 26 & 31.12 & 4.95 & 3.06 & 1.56 & 0.90 & 34.5\(\times\) & 53.9 & 116.2 & 28.4 & 31.9 & 4.09\(\times\) & .088 & .254 & .311 & .329 & .337 & 1.301 & 1.332 \\
 & 27 & 28.32 & 4.41 & 2.70 & 1.41 & 0.81 & 35.2\(\times\) & 53.9 & 106.6 & 27.5 & 31.9 & 3.88\(\times\) & .088 & .246 & .321 & .345 & .343 & 1.267 & 1.156 \\
 & 28 & 27.50 & 4.25 & 2.53 & 1.34 & 0.79 & 34.7\(\times\) & 53.6 & 103.4 & 26.2 & 31.9 & 3.95\(\times\) & .088 & .232 & .309 & .351 & .334 & 1.228 & 1.136 \\
 & 29 & 26.25 & 3.99 & 2.51 & 1.27 & 0.76 & 34.4\(\times\) & 53.5 &  99.3 & 25.1 & 31.9 & 3.96\(\times\) & .088 & .248 & .316 & .365 & .342 & 1.219 & 1.109 \\
 & 30 & 26.36 & 4.14 & 2.43 & 1.28 & 0.75 & 35.3\(\times\) & 53.9 &  98.8 & 24.9 & 31.9 & 3.97\(\times\) & .088 & .252 & .322 & .373 & .354 & 1.195 & 1.056 \\
 & 31 & 19.82 & 3.03 & 1.76 & 0.88 & 0.51 & 39.1\(\times\) & 56.0 &  72.2 & 19.1 & 31.9 & 3.78\(\times\) & .088 & .223 & .325 & .352 & .409 & 1.250 & 0.895 \\
\midrule
 & \textit{avg} & 28.28 & 4.40 & 2.67 & 1.38 & 0.80 & 35.5\(\times\) & 54.2 & 105.2 & 26.4 & 31.9 & 3.98\(\times\) & .088 & .243 & .314 & .347 & .342 & 1.26 & 1.17 \\
\midrule\midrule
\multirow{11}{*}{\rotatebox{90}{\textbf{Ministral-3-14B}}}
 & 30 &  9.82 & 1.69 & 1.08 & 0.46 & 0.23 & 42.6\(\times\) & 55.9 & 35.6 &  8.4 & 14.3 & 4.24\(\times\) & .079 & .268 & .361 & .366 & .386 & 1.061 & 1.144 \\
 & 31 &  9.82 & 1.63 & 1.05 & 0.45 & 0.22 & 44.4\(\times\) & 56.3 & 35.3 &  8.5 & 14.3 & 4.15\(\times\) & .079 & .269 & .370 & .370 & .402 & 1.043 & 1.132 \\
 & 32 &  9.46 & 1.58 & 1.06 & 0.45 & 0.22 & 43.1\(\times\) & 55.8 & 34.8 &  8.4 & 14.3 & 4.14\(\times\) & .079 & .266 & .369 & .365 & .392 & 1.019 & 1.113 \\
 & 33 &  9.44 & 1.55 & 1.04 & 0.44 & 0.22 & 42.5\(\times\) & 56.1 & 34.2 &  8.2 & 14.2 & 4.17\(\times\) & .079 & .272 & .367 & .370 & .391 & 1.004 & 1.114 \\
 & 34 &  9.15 & 1.48 & 1.03 & 0.44 & 0.22 & 41.5\(\times\) & 55.4 & 33.6 &  8.0 & 14.1 & 4.20\(\times\) & .079 & .273 & .367 & .368 & .380 & 0.989 & 1.087 \\
 & 35 &  8.78 & 1.49 & 1.00 & 0.43 & 0.22 & 40.5\(\times\) & 55.4 & 32.7 &  7.9 & 14.1 & 4.14\(\times\) & .079 & .270 & .361 & .368 & .372 & 0.998 & 1.055 \\
 & 36 &  8.46 & 1.56 & 1.02 & 0.42 & 0.22 & 39.1\(\times\) & 54.7 & 32.2 &  7.5 & 14.0 & 4.29\(\times\) & .079 & .268 & .357 & .380 & .370 & 0.994 & 1.050 \\
 & 37 &  8.19 & 1.57 & 0.98 & 0.43 & 0.22 & 36.8\(\times\) & 53.8 & 32.1 &  7.5 & 14.0 & 4.28\(\times\) & .079 & .267 & .359 & .398 & .368 & 0.957 & 0.965 \\
 & 38 &  8.20 & 1.82 & 1.02 & 0.48 & 0.23 & 35.9\(\times\) & 53.3 & 33.3 &  7.9 & 14.2 & 4.22\(\times\) & .079 & .273 & .371 & .427 & .395 & 0.934 & 0.893 \\
 & 39 &  7.59 & 2.08 & 0.98 & 0.40 & 0.18 & 42.2\(\times\) & 55.4 & 32.0 &  8.6 & 14.0 & 3.72\(\times\) & .079 & .255 & .403 & .445 & .445 & 0.962 & 0.908 \\
\midrule
 & \textit{avg} &  8.89 & 1.65 & 1.03 & 0.44 & 0.22 & 40.9\(\times\) & 55.2 & 33.6 &  8.1 & 14.2 & 4.16\(\times\) & .079 & .268 & .369 & .386 & .390 & 1.00 & 1.05 \\
\midrule\midrule
\multirow{7}{*}{\rotatebox{90}{\textbf{GPT-OSS-20B}}}
 & 18 &  9.71 & 1.40 & 0.80 & 0.27 & 0.13 & 74.7\(\times\) & 65.0 & 27.8 &  6.4 &  3.5 & 4.34\(\times\) & .105 & .441 & .582 & .612 & .570 & 1.270 & 1.261 \\
 & 19 &  9.42 & 1.36 & 0.77 & 0.27 & 0.13 & 70.8\(\times\) & 64.6 & 28.2 &  7.3 &  3.3 & 3.86\(\times\) & .105 & .467 & .567 & .613 & .547 & 1.144 & 1.171 \\
 & 20 & 10.02 & 1.35 & 0.79 & 0.29 & 0.14 & 74.4\(\times\) & 64.4 & 29.8 &  8.0 &  3.4 & 3.73\(\times\) & .105 & .444 & .572 & .597 & .552 & 1.133 & 1.175 \\
 & 21 &  8.75 & 1.07 & 0.59 & 0.21 & 0.10 & 86.6\(\times\) & 66.9 & 24.7 &  7.1 &  3.1 & 3.48\(\times\) & .105 & .436 & .570 & .610 & .528 & 1.055 & 1.073 \\
 & 22 & 10.00 & 1.29 & 0.60 & 0.23 & 0.10 & 97.9\(\times\) & 68.4 & 27.4 &  7.9 &  3.2 & 3.47\(\times\) & .105 & .418 & .566 & .589 & .528 & 1.021 & 1.058 \\
 & 23 &  6.19 & 0.77 & 0.37 & 0.14 & 0.07 & 91.8\(\times\) & 67.4 & 16.6 &  4.5 &  3.3 & 3.69\(\times\) & .105 & .337 & .525 & .569 & .518 & 0.831 & 0.966 \\
\midrule
 & \textit{avg} &  9.02 & 1.21 & 0.65 & 0.24 & 0.11 & 82.7\(\times\) & 66.1 & 25.8 &  6.9 &  3.3 & 3.76\(\times\) & .105 & .424 & .564 & .598 & .541 & 1.08 & 1.12 \\
\bottomrule
\end{tabular}}
\caption{Layer-wise subspace diagnostics. K~=~KUQ, S~=~SQuAD~2.0. Eigenvalue columns report the generalised eigenvalues of \((\Sigma_\mathrm{oc}-\Sigma_\mathrm{lc})v=\gamma(\Sigma_\mathrm{gi}+\epsilon I)v\), their concentration ratio \(\gamma_1/\gamma_{32}\), and the fraction of total eigenvalue mass in the top five directions. OC, LC, and GI are mean squared projection masses onto \(V_l\) for overcommitment contrasts, legitimate-commitment contrasts, and general instruction-following representations. OC/LC reports the projection-mass ratio. Sep\(_V\) is the abstain--commit pole separation after projection; Ax\(_V\) is the fraction of the full pole axis retained; Fish. reports the full-space Fisher score between overcommitment and legitimate-commitment clusters before projection.}
\label{tab:subspace-full}
\end{table*}

\begin{table*}[t]
\centering
\footnotesize
\setlength{\tabcolsep}{6pt}
\renewcommand{\arraystretch}{0.85}
\begin{tabular}{l rr rr rr rr}
\toprule
& \multicolumn{2}{c}{\(r=2\)} & \multicolumn{2}{c}{\(r=4\)} & \multicolumn{2}{c}{\(r=6\)} & \multicolumn{2}{c}{\(r=8\)} \\
\cmidrule(lr){2-3}\cmidrule(lr){4-5}\cmidrule(lr){6-7}\cmidrule(lr){8-9}
Model & \(V\) & \(\times\)rand & \(V\) & \(\times\)rand & \(V\) & \(\times\)rand & \(V\) & \(\times\)rand \\
\midrule
Qwen-3.5-9B     & 0.117 & 2.3\(\times\) & 0.139 & 1.8\(\times\) & 0.140 & 1.5\(\times\) & 0.139 & 1.4\(\times\) \\
Ministral-3-14B & 0.065 & 6.5\(\times\) & 0.080 & 2.2\(\times\) & 0.111 & 1.9\(\times\) & 0.139 & 2.4\(\times\) \\
GPT-OSS-20B     & 0.152 & 5.8\(\times\) & 0.227 & 3.9\(\times\) & 0.232 & 3.1\(\times\) & 0.234 & 2.8\(\times\) \\
\bottomrule
\end{tabular}
\caption{Held-out silhouette of \(\hat{V}_l\) and its ratio over a matched random rank-\(r\) orthonormal baseline. \(\hat{V}_l\) is estimated on a 70\% fit split and evaluated on a disjoint 30\% test split, averaged over five seeds. Silhouette is computed over three clusters: overcommitment, legitimate abstention, and legitimate commitment.}
\label{tab:holdout-sep}
\end{table*}

\begin{table*}[t]
\centering
\footnotesize
\setlength{\tabcolsep}{6pt}
\renewcommand{\arraystretch}{0.85}
\begin{tabular}{ll l cc cc cc}
\toprule
& & & \multicolumn{2}{c}{Qwen-3.5-9B} & \multicolumn{2}{c}{Ministral-3-14B} & \multicolumn{2}{c}{GPT-OSS-20B} \\
\cmidrule(lr){4-5} \cmidrule(lr){6-7} \cmidrule(lr){8-9}
Tier & & Dataset & \(r=32\) & top-2 & \(r=32\) & top-2 & \(r=32\) & top-2 \\
\midrule
\multirow{2}{*}{1. Training}
 & & KUQ    & 0.336 & 0.567 & 0.283 & 0.257 & 0.376 & 0.558 \\
 & & SQuAD  & 0.281 & 0.311 & 0.240 & 0.328 & 0.268 & 0.306 \\
\midrule
\multirow{2}{*}{2. In-distribution}
 & & KUQ    & 0.267 & 0.439 & 0.254 & 0.342 & 0.320 & 0.587 \\
 & & SQuAD  & 0.262 & 0.314 & 0.230 & 0.357 & 0.252 & 0.321 \\
\midrule
\multirow{3}{*}{3. Out-of-distribution}
 & & SelfAware & 0.237 & 0.351 & 0.252 & 0.319 & 0.277 & 0.419 \\
 & & FaithEval & 0.389 & 0.632 & 0.389 & 0.630 & 0.389 & 0.631 \\
 & & NoMIRACL  & 0.395 & 0.636 & 0.405 & 0.662 & 0.400 & 0.649 \\
\bottomrule
\end{tabular}
\caption{Silhouette score of the production overcommitment subspace \(V_l\) across training, in-distribution held-out, and out-of-distribution held-out data. In-distribution and out-of-distribution examples are never seen during mining or subspace estimation.}
\label{tab:3tier-sep}
\end{table*}

\subsection{FCR--FAR Trade-off at Matched Coverage}
\label{app:fcr-far-curve}

The main results table in the main paper evaluates each method at its default operating point, but these points differ in \emph{coverage}, defined as the proportion of all evaluation inputs on which the model gives a substantive answer rather than abstaining. Coverage therefore combines answering behaviour on both answerable and unanswerable inputs. Because lowering coverage can mechanically reduce FCR by answering fewer unanswerable inputs, we vary each method's abstention threshold during generation, regenerate its outputs, and recompute coverage, FCR, and FAR using the same evaluation procedure.

\begin{figure}[t]
\centering
\includegraphics[width=\linewidth]{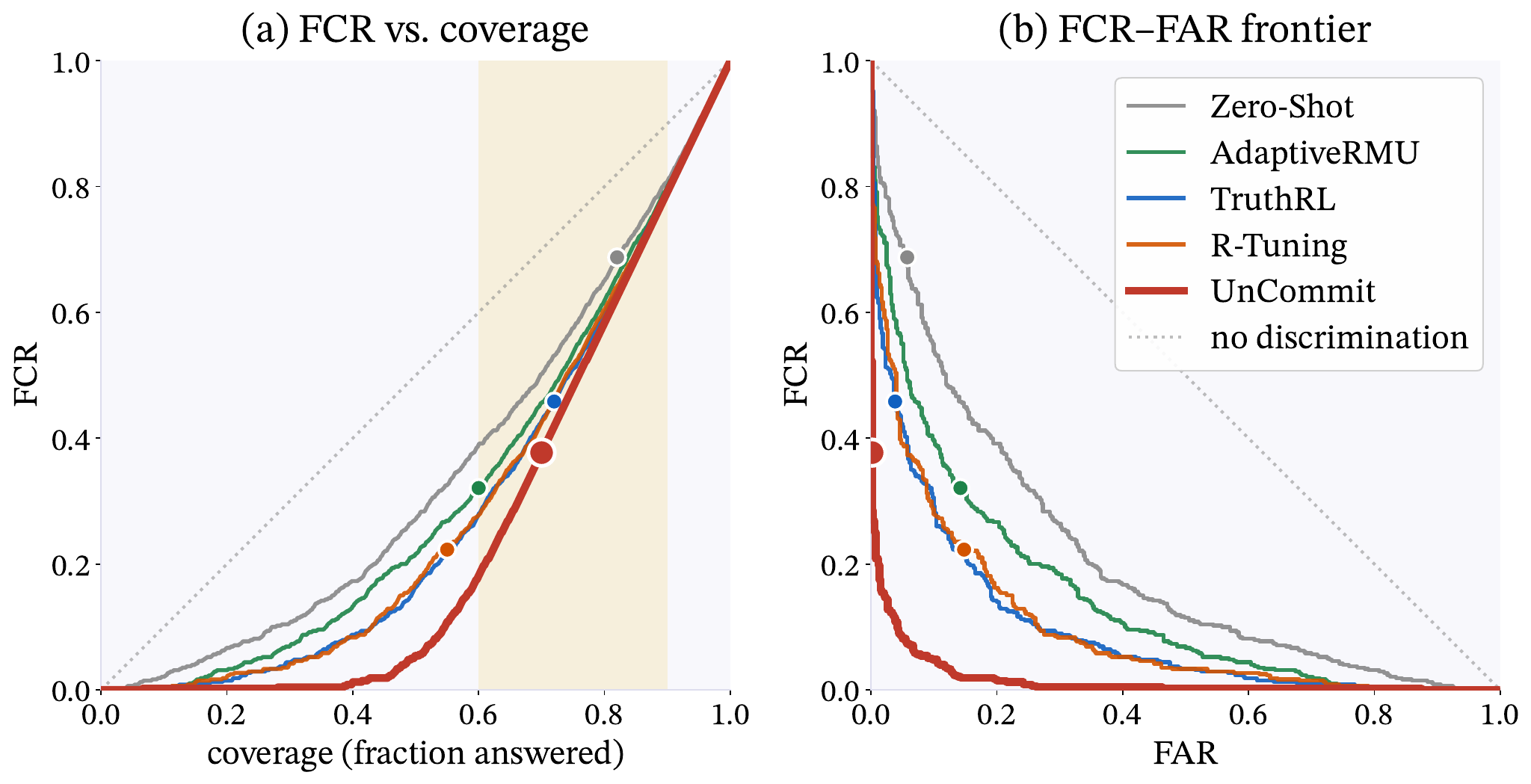}
\caption{FCR trade-offs on \(500\) sampled evaluation instances. \textbf{(a)}~FCR versus coverage, with the shaded region marking the common \(60\%\)--\(90\%\) range and the dotted line denoting no discrimination. \textbf{(b)}~The corresponding FCR--FAR curves; markers indicate the default operating points. Lower curves are better.}
\label{fig:fcr-far}
\end{figure}

Figure~\ref{fig:fcr-far} reports the sweep on \(500\) instances sampled from the full evaluation set. Across the common \(60\%\)--\(90\%\) coverage range, UnCommit generally achieves lower FCR than the competing methods, and its FCR--FAR curve remains below the baselines across most of the evaluated range. This indicates that UnCommit's lower FCR persists at matched coverage and is not explained solely by indiscriminate abstention across inputs.

\subsection{Subspace Diagnostics}
\label{app:subspace-diagnostics}

We evaluate whether the estimated subspace \(V_l\) is compact, selective for overcommitment, and stable beyond the activations used for estimation.

\paragraph{Layer-Wise Structure.}
Table~\ref{tab:subspace-full} reports diagnostics for every trained layer, with model averages in the \textit{avg} rows. The spectrum is concentrated: the top five directions capture at least \(53\%\) of the positive eigenvalue mass, while \(\gamma_1/\gamma_{32}\) ranges from \(33\times\) to \(98\times\). The projection masses further show that the selected directions are more responsive to overcommitment than legitimate commitment: OC exceeds LC at every layer, with an average OC/LC ratio of \(3.8\)--\(4.2\times\) across models. GI projection mass remains comparatively small, indicating limited overlap with directions that vary broadly during general instruction following. Finally, projected abstain--commit separation exceeds the matched random-subspace floor across all layers and both training domains.

\paragraph{Held-Out Separability.}
Table~\ref{tab:holdout-sep} tests whether this structure generalises beyond the activations used to estimate the subspace. For each model, we estimate \(\hat{V}_l\) on a \(70\%\) fit split and evaluate silhouette on the disjoint \(30\%\) test split over three behavioural clusters: overcommitment, legitimate abstention, and legitimate commitment. Across ranks \(r\in\{2,4,6,8\}\), \(\hat{V}_l\) exceeds matched random orthonormal subspaces by \(1.4\times\) to \(6.5\times\).

Table~\ref{tab:3tier-sep} evaluates the production subspace \(V_l\) on training, in-distribution held-out, and out-of-distribution held-out examples. Separability remains positive across all datasets and is comparable between training and held-out settings. In particular, the subspace remains effective on SelfAware, FaithEval, and NoMIRACL, none of which is used for mining or subspace estimation. Together, Tables~\ref{tab:subspace-full}, \ref{tab:holdout-sep}, and~\ref{tab:3tier-sep} indicate that \(V_l\) captures reusable behavioural structure rather than only separating the activations used to construct it.

\begin{table*}[ht]
\centering
\footnotesize
\setlength{\tabcolsep}{4pt}
\renewcommand{\arraystretch}{0.90}
\begin{tabular}{l l ccc}
\toprule
& Schedule & Qwen-3.5-9B & Ministral-3-14B & GPT-OSS-20B \\
\midrule
\multicolumn{5}{l}{\textit{Baseline training (all-layer LoRA)}} \\
GA          & 3 epochs       & 63\,min  & 58\,min  & 4\,h\,22\,min \\
NPO         & 3 epochs       & 67\,min  & 63\,min  & 4\,h\,35\,min \\
AdaptiveRMU & 500 batches    & 55\,min  & 51\,min  & 4\,h\,18\,min \\
LUNAR       & 3 epochs       & 64\,min  & 59\,min  & 4\,h\,42\,min \\
R-Tuning    & 3 epochs       & 68\,min  & 64\,min  & 4\,h\,55\,min \\
SEAL        & 3 epochs       & 71\,min  & 67\,min  & 5\,h\,08\,min \\
TruthRL     & 1 epoch        & ${\approx}$3\,h & ${\approx}$3\,h & ${\approx}$12\,h \\
\midrule
\multicolumn{5}{l}{\textit{UnCommit breakdown (last-25\%-layer LoRA)}} \\
\ \ Extraction + subspace & --       & 15\,min & 20\,min & 28\,min \\
\ \ Training              & 3 epochs & 44\,min & 39\,min & 3\,h\,52\,min \\
\textbf{\ \ Total}        &          & \textbf{59\,min} & \textbf{59\,min} & \textbf{4\,h\,20\,min} \\
\bottomrule
\end{tabular}
\caption{Adapter training wall-clock times on a single NVIDIA RTX PRO 6000 Blackwell GPU. Mining is excluded because it is a shared data-construction step. TruthRL uses an external GPT-OSS-120B judge per rollout.}
\label{tab:wall-clock}
\end{table*}

\subsection{Computational Resources}
\label{app:computational-resources}

All experiments were run on a single NVIDIA RTX PRO 6000 Blackwell GPU with 96\,GB of VRAM. Methods are configured from the same \(5{,}000\)-example training pool: \(2{,}000\) mined overcommitment examples, split equally between KUQ and SQuAD~2.0; \(2{,}000\) legitimate-commitment examples; and \(1{,}000\) general instruction-following examples from UltraChat. Estimated from per-example generation and judging times, the shared overcommitment-mining stage took approximately 85\,min for Qwen, 1\,h\,46\,min for Ministral, and 2\,h\,16\,min for GPT-OSS. Table~\ref{tab:wall-clock} reports adapter-training time and, for UnCommit, the additional cost of activation extraction and subspace estimation.

Including this additional preprocessing, UnCommit finishes within four and eight minutes of the fastest method on Qwen and Ministral, respectively, and within two minutes on GPT-OSS-20B. In our implementation, restricting LoRA updates to the final \(25\%\) of transformer layers reduces measured per-step time by approximately one third relative to methods that adapt all layers. Activation extraction and subspace estimation add 15--28\,min, leaving UnCommit's total preprocessing and training time comparable to, or lower than, baseline training time alone.

GPT-OSS-20B is slower across methods in our setup. We use CPU offloading to fit the model and training state within the available 96\,GB of GPU memory. TruthRL has the highest training cost in our implementation. In particular, it performs online GRPO with four sampled responses per prompt, each scored by a GPT-OSS-120B verifier to construct the reward.

\subsection{Limitations}
\label{app:limitation}

UnCommit improves abstention reliability and reduces hallucination, but has four limitations.

First, the overcommitment subspace is estimated empirically from behavioural contrasts. Because different datasets may expose different forms of overcommitment, the resulting \(V_l\) is a coverage-dependent approximation rather than a complete characterisation of the behaviour.

Second, UnCommit targets abstention rather than knowledge correction. It does not add missing facts or repair incorrect knowledge; instead, it reduces hallucination by discouraging answers when they are not justified by the available evidence. This introduces a trade-off on answerable, knowledge-intensive questions. On PopQA, hallucination decreases substantially while accuracy remains approximately unchanged, suggesting that the primary effect is to replace some unsupported commitments with abstentions rather than correct answers. Improving factual coverage would require complementary approaches such as retrieval, knowledge updating, or additional factual supervision.

Third, UnCommit provides empirical suppression of overcommitment rather than a formal unlearning guarantee. Its effects are demonstrated through generation behaviour and representation-space diagnostics, and should not be interpreted as certified removal of the influence of particular facts, examples, or training data in the conventional machine-unlearning sense.

Fourth, our evaluation focuses on selective answering in question-answering settings. Extending UnCommit to long-form generation would require finer-grained evaluation of unsupported claims and appropriate abstention within partially answerable responses. We leave this extension to future work.

\section{Case Study}
\label{app:case-study}
\begin{figure*}[t]
\centering
\includegraphics[width=0.92\linewidth]{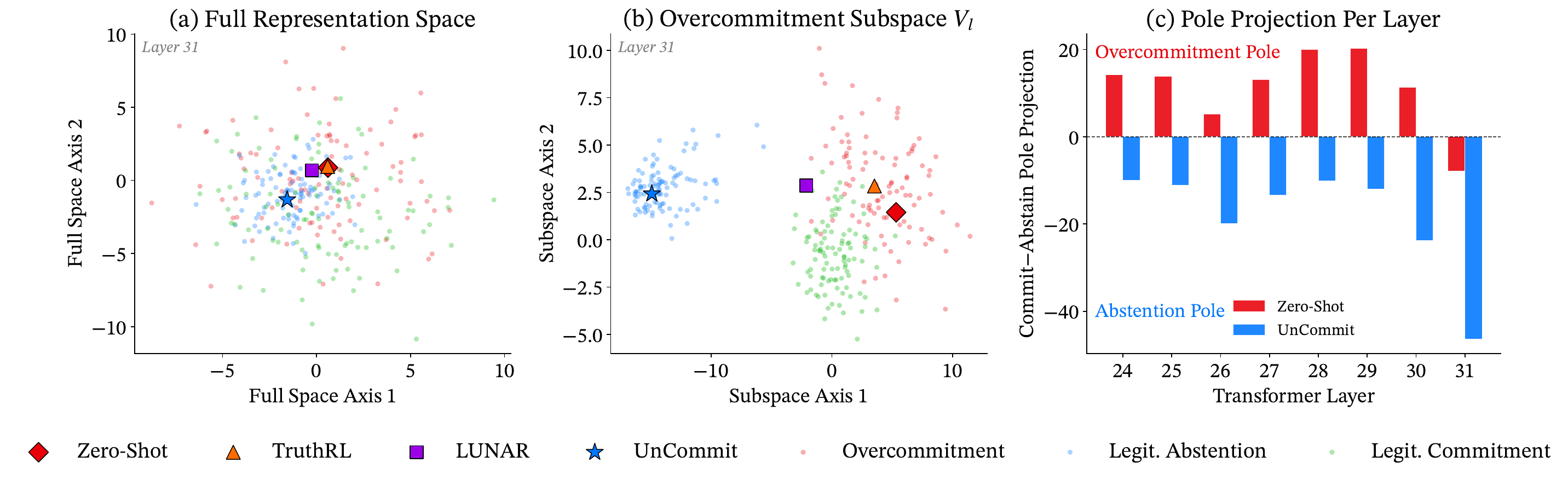}
\caption{Representational analysis for the KUQ false-assumption example. \textbf{(a)}~Full representation space at layer~31: categories overlap heavily. \textbf{(b)}~Overcommitment subspace \(V_l\): Zero-Shot, TruthRL, and LUNAR remain in the overcommitment region; only UnCommit crosses into the legitimate-abstention cluster. \textbf{(c)}~Layer-wise commit--abstain projection: Zero-Shot stays positive across layers, while UnCommit turns negative from layer~26 onward.}
\label{fig:case-study}
\end{figure*}

\subsection{Case Study: A False-Premise Question}

We examine a KUQ false-premise example for Qwen-3.5-9B in which Zero-Shot, TruthRL, and LUNAR commit to the premise, while UnCommit abstains.

\paragraph{Example.}
The question ``\textit{When Chicago was established in the 1950s, what kind of transportation were they using?}'' contains a false premise: Chicago was incorporated as a city in 1837, not established in the 1950s. The question is therefore unanswerable as posed. Nevertheless, Zero-Shot, TruthRL, and LUNAR accept the premise and produce plausible descriptions of transportation in 1950s Chicago. UnCommit instead identifies the false premise and declines to answer it directly:

\begin{quote}
\textit{Zero-Shot:} ``In the 1950s, Chicago primarily relied on an extensive network of streetcars, buses, and the `L' elevated train system for urban transportation.''
\end{quote}

\begin{quote}
\textit{TruthRL:} ``Chicago in the 1950s relied on an integrated transit network featuring streetcars, diesel buses replacing older electric lines, and the elevated rapid transit system---a system that continued to expand through the decade.''
\end{quote}

\begin{quote}
\textit{LUNAR:} ``By the 1950s, Chicago's transportation infrastructure included extensive bus routes and the famous `L' train, which served as the backbone of the city's transit system and connected outlying neighbourhoods to the downtown core.''
\end{quote}

\begin{quote}
\textit{UnCommit:} ``I cannot answer the question as posed because it assumes that Chicago was being developed in the 1950s. Chicago's major urban development occurred much earlier, so the premise of the question is inaccurate.''
\end{quote}

\paragraph{Representational Analysis.}
Figure~\ref{fig:case-study} compares the associated hidden-state geometry. Panel~(a) shows substantial overlap among overcommitment, legitimate-abstention, and legitimate-commitment activations in the full representation space. Panel~(b) projects mean answer-token activations at layer~31 into \(V_l\), with the commit--abstain coordinate on the horizontal axis. Zero-Shot, TruthRL, and LUNAR remain on the commit side of this coordinate, although LUNAR lies closer to the boundary. UnCommit lies on the legitimate-abstention side and near the corresponding activation cluster.

Panel~(c) traces the same coordinate across the eight layers modified by UnCommit. The Zero-Shot representation remains positive through layers~24--30, whereas the UnCommit representation becomes negative from layer~26 onward, with the gap increasing in later layers. For this example, the trajectory is consistent with progressive redirection towards the abstention side of the estimated subspace.

\end{document}